\documentclass[conference]{IEEEtran}
\usepackage{cite}
\usepackage{amsmath,amssymb,amsfonts}
\usepackage{algorithmic}
\usepackage{graphicx}
\usepackage{textcomp}
\usepackage{xcolor}
\usepackage{booktabs}
\usepackage{url}
\usepackage{tikz}
\usetikzlibrary{arrows.meta,positioning,calc}
\def\BibTeX{{\rm B\kern-.05em{\sc i\kern-.025em b}\kern-.08em
    T\kern-.1667em\lower.7ex\hbox{E}\kern-.125emX}}

\newcommand{\fw}{Web-to-Table}
\newcommand{\bench}{W2T-Bench}
\newcommand{\llmname}{gpt-6.1-sol}
\newcommand{\repourl}{\url{https://github.com/wbsg-uni-mannheim/web-to-table/}}

\begin{document}

\title{Web-to-Table: A Comparison of RAG Pipelines for Web-based Table Completion}

\author{\IEEEauthorblockN{Thu-Huong Vu}
\IEEEauthorblockA{\textit{Data and Web Science Group} \\
\textit{University of Mannheim}\\
Mannheim, Germany \\
thu.vu@students.uni-mannheim.de}
\and
\IEEEauthorblockN{Christian Bizer}
\IEEEauthorblockA{\textit{Data and Web Science Group} \\
\textit{University of Mannheim}\\
Mannheim, Germany \\
christian.bizer@uni-mannheim.de}
}

\maketitle

\begin{abstract}
Tables that describe entities by their attributes are a common way to collect and compare information, but the values needed to fill such tables are often spread over web pages that differ in format, recency and reliability. Retrieval-augmented generation (RAG) can fill table cells from the live web and link every value to the evidence that supports it, yet it is unclear how retrieval for this task is best organised. We compare three RAG pipelines within Web-to-Table, an evaluation framework in which all pipelines share entity matching, evidence-only extraction and deterministic data fusion, and differ mainly in their retrieval strategy. The value-wise pipeline searches once per cell, the record-wise pipeline once per entity, and the adaptive RAG pipeline performs additional searches, with queries written by the language model, wherever evidence remains insufficient. On W2T-Bench, a new benchmark of 1,200 cells on products, cities and athletes with multi-hop attributes and the reference sources excluded, the adaptive RAG pipeline was the most accurate on every dataset across three rounds. It reached 89.9\% cell accuracy against 85.1\% and 70.4\%, while issuing 41\% fewer searches and incurring approximately 26\% lower cost than the value-wise pipeline. All pipelines achieved approximately 95\% precision on filled cells, so they differed mainly in how many cells they could fill. 
\end{abstract}


\section{Introduction}
\label{sec:intro}

Relational tables describe a set of entities, such as products, cities or people, by a shared set of attributes, which makes values comparable \cite{zhang2020web}. The rows and columns of such a table are often defined before its values are known. An analyst who compares cities as candidate office locations may ask for the country, the population, the current mayor and whether the city's population exceeds that of its national capital. Some of these values appear on almost every page about a city, others rarely, and some nowhere as such. Pages may report the metropolitan area instead of the city proper or a mayor who has since left office, and a search for Berlin, New Hampshire, may return pages about the German capital. For every cell, the analyst searches, verifies the entity, normalises the value, cross-checks it and leaves the cell empty if no page states it. Gathering such information has long been described as highly labour-intensive \cite{yakout2012infogather}.

Large language models (LLMs) offer a shortcut, but their \emph{parametric} knowledge tends to be incomplete for less popular entities \cite{mallen2023not, wei2024measuring}, can be outdated, and gives no indication of where a value comes from \cite{gao2023retrieval}. For instance, \cite{berkovitch2025generating} showed that for the task of generating Wikipedia tables from parametric knowledge, the F1 score of the best tested LLM only reached 30.9\% even with the entity keys given.
Besides \emph{recency}, a central motivation for retrieval is therefore \emph{traceability}. If every filled value is connected to evidence from the web, such as the page, its date and the cited passage, a user can check whether this evidence supports each cell instead of trusting the model. Retrieval-augmented generation (RAG) provides this connection \cite{lewis2020retrieval, gao2023retrieval} and has developed towards agentic systems that search again when evidence is insufficient \cite{singh2025agentic, li2025towards, huang2025deep}. Most RAG systems, however, produce free-form text.

\begin{figure*}[!t]
	\centering
	\resizebox{0.92\textwidth}{!}{%
		\begin{tikzpicture}[
			font=\scriptsize,
			cell/.style={draw=black!35, minimum width=1.5cm, text width=1.45cm, minimum height=0.6cm, align=center, inner sep=1pt, font=\scriptsize},
			ecell/.style={cell, minimum width=2.0cm, text width=1.95cm, fill=black!4, font=\scriptsize\bfseries},
			hd/.style={cell, fill=black!10, font=\scriptsize\bfseries, minimum height=0.7cm},
			ehd/.style={ecell, fill=black!10, minimum height=0.7cm},
			q/.style={cell, text=black!35},
			ok/.style={cell, fill=green!12},
			tgt/.style={draw=orange!85!black, very thick},
			page/.style={draw=black!45, fill=white, minimum width=2.35cm, minimum height=2.2cm, inner sep=0pt},
			chip/.style={draw, rounded corners=5pt, inner sep=2.5pt, minimum height=0.42cm, font=\scriptsize},
			stp/.style={circle, fill=blue!60!black, text=white, inner sep=0.5pt, minimum size=0.42cm, font=\scriptsize\bfseries},
			stl/.style={font=\scriptsize\itshape, text=blue!60!black, anchor=west},
			arr/.style={-{Stealth[length=1.8mm]}, semithick},
			flow/.style={-{Stealth[length=2.2mm]}, thick, orange!85!black},
			panel/.style={font=\small\bfseries, anchor=west}
			]
			\node[panel] at (-0.05,0.85) {(a) Input};
			\node[ehd] at (1.0,0) {City};
			\node[hd] at (2.75,0) {Country}; \node[hd] at (4.25,0) {Mayor}; \node[hd] at (5.75,0) {Exceeds capital};
			\node[ecell] at (1.0,-0.65) {Berlin};
			\node[ecell] at (1.0,-1.25) {Berlin (New Hampshire)};
			\foreach \x in {2.75,4.25,5.75} {\node[q] at (\x,-0.65) {?}; \node[q] at (\x,-1.25) {?};}
			\node[cell, tgt] (target) at (5.75,-1.25) {?};
			\node[panel] at (10.45,0.85) {(c) Output};
			\node[ehd] at (11.5,0) {City};
			\node[hd] at (13.25,0) {Country}; \node[hd] at (14.75,0) {Mayor}; \node[hd] at (16.25,0) {Exceeds capital};
			\node[ecell] at (11.5,-0.65) {Berlin};
			\node[ecell] at (11.5,-1.25) {Berlin (New Hampshire)};
			\node[ok] at (13.25,-0.65) {Germany}; \node[ok] at (14.75,-0.65) {Kai Wegner}; \node[ok] at (16.25,-0.65) {false};
			\node[ok] at (13.25,-1.25) {United States}; \node[ok] at (14.75,-1.25) {Robert Cone};
			\node[ok, tgt] (out) at (16.25,-1.25) {false};
			\draw[-{Triangle[length=3mm, width=4mm]}, line width=2.5mm, black!12] (7.1,-0.6) -- (9.85,-0.6);
			\node[panel] at (-0.05,-2.2) {(b) Evidence for one cell};
			\node[chip, draw=black!40, fill=white, minimum height=0.48cm, inner xsep=4pt, text width=7.4cm, align=left] (query) at (5.75,-2.8) {Provide whether the city proper's population exceeds that of its country's capital as of 2026};
			\draw[black!70, thick] ($(query.west)+(-0.3,0.04)$) circle (0.09); \draw[black!70, thick] ($(query.west)+(-0.25,-0.01)$) -- ++(0.1,-0.1);
			\draw[flow] (target.south) -- (query.north);
			\node[stp] (n1) at (0.25,-2.75) {1}; \node[stl] at (n1.east) {search};
			\node[draw=orange!50, fill=orange!6, rounded corners=6pt, minimum width=7.9cm, minimum height=3.0cm] (webbg) at (5.75,-4.75) {};
			\node[font=\scriptsize\itshape, text=orange!60!black, anchor=south west] at (webbg.south west) {live web};
			\foreach \x/\t/\n in {3.2/Berlin/p1, 5.75/{Berlin, NH}/p2, 8.3/{Washington, D.C.}/p3} {
				\node[page] (\n) at (\x,-4.6) {};
				\fill[black!8] ($(\n.north west)+(0.01,-0.01)$) rectangle ($(\n.north east)+(-0.01,-0.36)$);
				\node[font=\scriptsize\bfseries, anchor=north] at ($(\n.north)+(0,-0.04)$) {\t};
				\foreach \yy/\w in {0.55/1.5, 0.8/1.2, 1.4/1.45, 1.65/1.0} {\fill[black!15, rounded corners=0.5pt] ($(\n.north west)+(0.2,-\yy)$) rectangle ++(\w,-0.1);}
				\draw[arr, black!60] (query.south) -- (\n.north);
			}
			\node[fill=yellow!45, font=\scriptsize, inner sep=1pt] at ($(p2.north)+(0,-1.1)$) {population 9.5k};
			\node[fill=yellow!45, font=\scriptsize, inner sep=1pt] at ($(p3.north)+(0,-1.1)$) {population 0.70M};
			\node[font=\scriptsize, text=black!45, inner sep=1pt] at ($(p1.north)+(0,-1.1)$) {capital of Germany};
			\foreach \n/\r in {p1/0.92, p2/0.47, p3/0.88} {\node[font=\scriptsize, text=black!60, anchor=south] at ($(\n.south)+(0,0.03)$) {reputation \r};}
			\draw[red!75!black, line width=1.5pt] ($(p1.north west)+(0.2,-0.45)$) -- ($(p1.south east)+(-0.2,0.35)$);
			\draw[red!75!black, line width=1.5pt] ($(p1.north east)+(-0.2,-0.45)$) -- ($(p1.south west)+(0.2,0.35)$);
			\foreach \n in {p2,p3} {\node[circle, fill=green!55!black, text=white, inner sep=0.4pt, font=\scriptsize] at ($(\n.north east)+(-0.05,-0.05)$) {$\checkmark$};}
			\node[stp] (n2) at (0.25,-3.6) {2}; \node[stl] at (n2.east) {match};
			\node[chip, draw=green!50!black, fill=green!8] (der) at (6.95,-6.8) {9.5k $<$ 0.70M $\Rightarrow$ false};
			\draw[arr] (p2.south) -- ($(der.north)+(-0.3,0)$);
			\draw[arr] (p3.south) -- ($(der.north)+(0.3,0)$);
			\node[stp] (n3) at (0.25,-6.8) {3}; \node[stl] at (n3.east) {extract};
			\node[chip, draw=green!50!black, fill=green!8] (c1) at (11.7,-3.95) {false \textcolor{black!50}{(S2, S3)}};
			\node[chip, draw=green!50!black, fill=green!8] (c2) at (11.7,-4.6) {false \textcolor{black!50}{(S4)}};
			\node[chip, draw=black!50, fill=black!4] (c3) at (11.7,-5.25) {true \textcolor{black!50}{(S5)}};
			\draw[arr] (der.east) -| ($(c1.west)+(-0.45,0)$) -- (c1.west);
			\node[draw=blue!60!black, fill=blue!6, rounded corners=2pt, inner sep=3pt, align=center, font=\scriptsize] (fuse) at (13.9,-4.6) {fusion resolver\\(e.g., voting)};
			\foreach \c in {c1,c2,c3} {\draw[arr] (\c.east) -- (fuse.west);}
			\node[stp] (n4) at ($(fuse.north)+(-0.3,0.55)$) {4}; \node[stl] at (n4.east) {fuse};
			\node[chip, draw=green!50!black, fill=green!15, font=\scriptsize\bfseries] (res) at (16.25,-4.6) {false};
			\draw[arr] (fuse.east) -- (res.west);
			\draw[flow] (res.north) -- (out.south);
			\node[draw=black!35, fill=white, rounded corners=1pt, font=\scriptsize, text=black!70, align=center, inner sep=2pt, anchor=north] at ($(res.south)+(0,-0.25)$) {sources, dates,\\resolver, rationale};
	\end{tikzpicture}}
	\caption{Web-based table completion for the cell \emph{population exceeds national capital} of Berlin (New Hampshire). (a)~Given a schema and a list of entities, the pipelines attempt to fill every missing cell. (b)~\textbf{1}~A search sends a query to the web, from which the reference sources are excluded, and each source receives a reputation score. \textbf{2}~Entity matching removes a page about the German capital but keeps a page about Washington, D.C., since it is needed to answer the query. \textbf{3}~Extraction derives a candidate by comparing the two populations, while other sources yield further, possibly conflicting candidates. \textbf{4}~A deterministic resolver chooses one value. (c)~Every filled value stays connected to its sources, dates, resolver and rationale.}
	\label{fig:task}
\end{figure*}
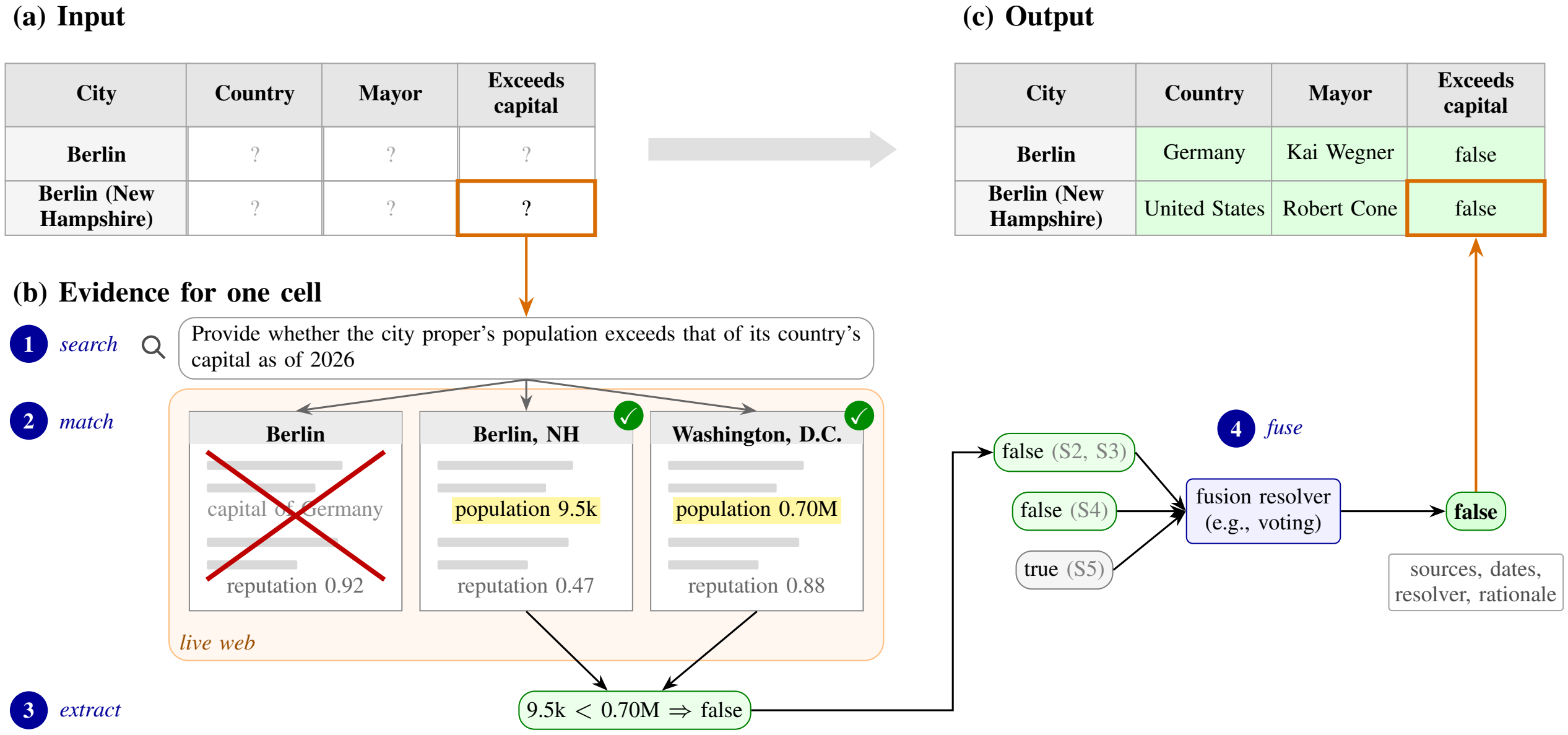

 This paper investigates \emph{web-based table completion} \cite{zhang2020web} using RAG pipelines. We address the following task: A user provides a schema specifying the attributes of interest, each with a type, a unit or format, and a short description, and a list of entity names, possibly with some cells already known. Every cell to be filled should receive the value that holds for the entity, using only evidence retrieved from the web, together with provenance information about the sources behind it (Fig.~\ref{fig:task}). Unlike in question answering, values must be normalised to a common format \cite{zhang2013infogather+}, retrieved pages may concern another entity \cite{yang2025data} or be outdated or differently scoped \cite{ge2025resolving}, some attributes need facts about a second entity, and a cell without evidence should stay empty \cite{zhang2019auto}. These are classical concerns of data integration \cite{bleiholder2009data, steiner2026automatic} and claim verification \cite{dmonte2026claim}.

Existing systems fill tables from web tables or knowledge bases \cite{yakout2012infogather, zhang2019auto} or impute values from data lakes in a single pass \cite{glass2023retrieval, shi2025data, yang2025data}, and agents that fill tables from the live web complete only about 5\% of the tables without an error \cite{wong2026widesearch}. To the best of our knowledge, no prior work has systematically compared cell-wise, entity-wise, and iterative retrieval strategies for this task under otherwise identical conditions.

This paper investigates how different RAG pipelines for web-based table completion affect accuracy, coverage, and cost. We address two research questions. First, we investigate how two static RAG pipelines, a \emph{value-wise} pipeline that searches once per cell and a \emph{record-wise} pipeline that searches once per entity, compare in terms of accuracy, coverage, and cost to an \emph{adaptive} pipeline that performs additional, targeted searches when evidence is insufficient (RQ1). Second, we investigate how the relative effectiveness of these pipelines depends on attribute difficulty and entity web coverage (RQ2). As a secondary analysis, we examine whether providing known attribute values in partially completed tables improves the retrieval of missing values.

The contributions of the paper are as follows:
\begin{enumerate}
\item \emph{An evaluation framework.} We introduce \fw{}, an evaluation framework in which pipelines share retrieval, entity matching, evidence-only extraction and deterministic data fusion, so that every filled value remains connected to its sources and every run can be repeated on its cached evidence.
\item \emph{Three pipelines.} We design value-wise, record-wise, and adaptive RAG pipelines that differ in their retrieval granularity and degree of flexibility. The adaptive RAG pipeline has bounded flexibility: rules decide when to search and stop, and the LLM only formulates targeted queries.
\item \emph{A benchmark.} We present \bench{}, a benchmark of 1{,}200 cells on products, cities and athletes of the 2026 Winter Olympics, with graded attribute difficulty and entity coverage, multi-hop attributes, namesakes, time-sensitive facts and cells without a true value, whose reference sources are excluded from retrieval.
\item \emph{An empirical comparison.} We compare the pipelines across three rounds and trace every failing cell to the stage where its evidence was lost. The results suggest that the adaptive RAG pipeline is the most accurate, at lower cost than per-cell retrieval. The qualitative error analysis identifies insufficient, outdated and conflicting web evidence as recurring causes of failures.
\end{enumerate}

Section~\ref{sec:pipelines} describes the pipelines and the shared components, Section~\ref{sec:bench} the benchmark and metrics, Section~\ref{sec:setup} the experimental setup and Section~\ref{sec:results} the results. Section~\ref{sec:related} discusses related work, and Section~\ref{sec:conclusion} concludes the paper. The code, benchmark and prompts are available in the project repository on GitHub\footnote{\url{https://github.com/wbsg-uni-mannheim/web-to-table/}}.

\section{The Pipelines}
\label{sec:pipelines}

\begin{figure*}[!t]
\centering
\begin{tikzpicture}[
	font=\footnotesize, y=0.68cm,
	box/.style={draw, rounded corners=2pt, align=center, minimum height=0.58cm, inner sep=2pt},
	shared/.style={box, fill=black!6},
	stage/.style={box, fill=blue!6, minimum width=2.4cm},
	llm/.style={box, fill=orange!12, minimum width=2.4cm},
	arr/.style={-{Stealth[length=2mm]}, semithick},
	lbl/.style={font=\scriptsize\itshape, text=black!70}
	]
	\node[shared, minimum width=16.4cm] (in) at (0,0) {\textbf{Input:} schema (type, unit/format, description, resolver) $\cdot$ entities $\cdot$ prefilled cells};
	\node[shared, minimum width=16.4cm, align=center] (out) at (0,-7.15) {\textbf{Output:} fuse (per-attribute resolver) $\rightarrow$ type cast $\rightarrow$ table assemble $\rightarrow$ write augmented table $+$ run traces};

	\node[lbl, fill=white] (p1t) at (-5.6,-0.95) {P1: for each cell to be filled};
	\node[stage] (p1r) at (-5.6,-1.9) {Retrieve\\\scriptsize cell query, top-$k$};
	\node[llm]   (p1m) at (-5.6,-3.2) {Entity matching\\\scriptsize query-aware};
	\node[llm]   (p1e) at (-5.6,-4.5) {Extraction\\\scriptsize cell template};
	\node[lbl]   (p1x) at (-5.6,-5.6) {one attribute, cross-source};

	\node[lbl, fill=white] (p2t) at (0,-0.95) {P2: for each entity};
	\node[stage] (p2r) at (0,-1.9) {Retrieve\\\scriptsize entity query, top-$k$};
	\node[llm]   (p2m) at (0,-3.2) {Entity matching\\\scriptsize entity-only};
	\node[llm]   (p2e) at (0,-4.5) {Extraction\\\scriptsize record template};
	\node[lbl]   (p2x) at (0,-5.6) {all attributes, per source};

	\node[lbl, fill=white] (p3t) at (5.3,-0.95) {P3: for each entity, loop};
	\node[box, fill=green!8, minimum width=3.4cm] (p3ev) at (5.3,-1.9) {Evaluate memory\\\scriptsize tag attributes, choose turn};
	\node[stage, minimum width=1.6cm] (p3E) at (4.35,-3.2) {Entity turn\\\scriptsize as P2};
	\node[stage, minimum width=1.6cm] (p3C) at (6.25,-3.2) {Cell turn\\\scriptsize as P1};
	\node[llm, minimum width=3.4cm] (p3s) at (5.3,-4.5) {Query generation (cell turn)\\matching $\cdot$ extraction};
	\node[box, fill=green!8, minimum width=3.4cm] (p3mem) at (5.3,-5.75) {Working memory (candidates)};

	\draw[semithick] (in.south -| p1t) -- (p1t.north); \draw[arr] (p1t.south) -- (p1r);
	\draw[semithick] (in.south -| p2t) -- (p2t.north); \draw[arr] (p2t.south) -- (p2r);
	\draw[semithick] (in.south -| p3t) -- (p3t.north); \draw[arr] (p3t.south) -- (p3ev);
	\draw[arr] (p1r) -- (p1m); \draw[arr] (p1m) -- (p1e);
	\draw[arr] (p2r) -- (p2m); \draw[arr] (p2m) -- (p2e);
	\draw[arr] (p3ev) -- (p3E); \draw[arr] (p3ev) -- (p3C);
	\draw[arr] (p3E) -- (p3s); \draw[arr] (p3C) -- (p3s);
	\draw[arr] (p3s) -- (p3mem);
	\coordinate (loopx) at (7.45,0);
	\draw[arr] (p3mem.east) -- (p3mem.east -| loopx) |- (p3ev.east);
	\node[lbl, rotate=90, anchor=north] at ($(loopx |- p3s)+(0.08,0)$) {until stop};

	\draw[arr] (p1x) -- (p1x |- out.north);
	\draw[arr] (p2x) -- (p2x |- out.north);
	\draw[arr] (p3mem) -- (p3mem |- out.north);
\end{tikzpicture}
\caption{The three pipelines of \fw{}. They share retrieval (blue), the LLM stages (orange) and fusion. P3's entity turns repeat P2's sequence, and its cell turns run P1's sequence on a query written by the model, until every attribute is sufficient or the search budget is spent.}
\label{fig:pipelines}
\end{figure*}
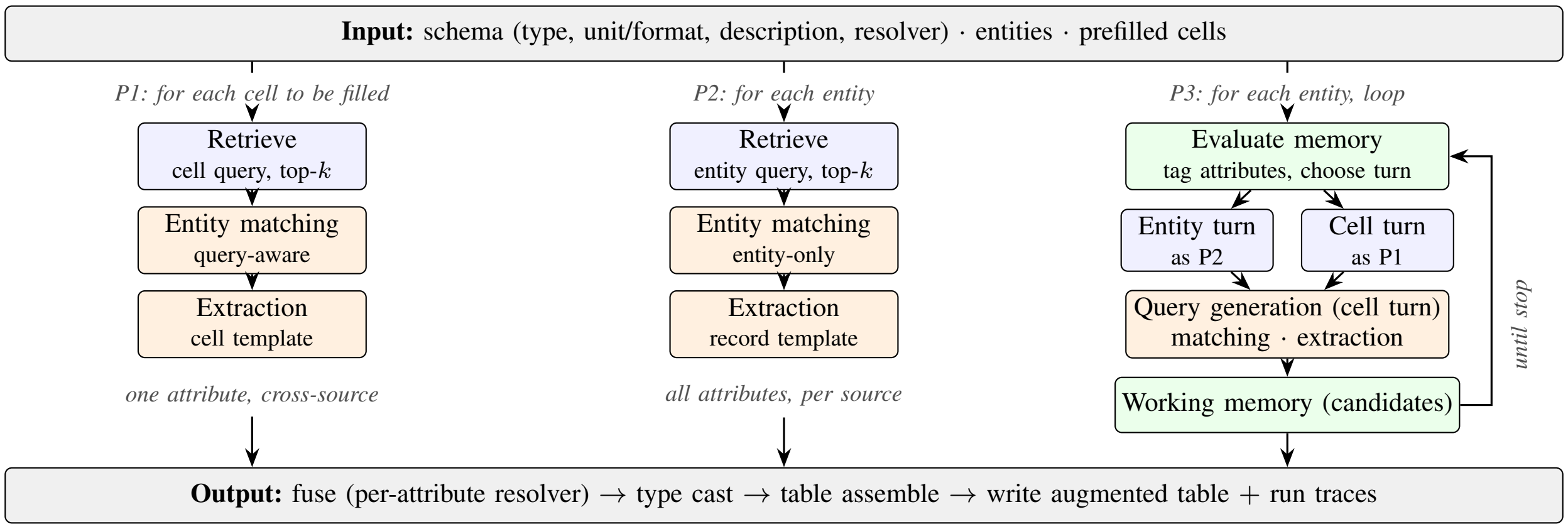

The three pipelines turn retrieved pages into \emph{candidate values}, each representing a possible value of an attribute supported by one or more sources with its date, URL, reputation and a short rationale. They share the same retrieval module, matching and extraction stages and fusion step (Section~\ref{sec:shared}) and differ mainly in how they organise retrieval (Fig.~\ref{fig:pipelines}, Table~\ref{tab:pipelines}). Since all pipelines process the retrieved sources with the same stages, differences between them can largely be attributed to their retrieval granularity and degree of flexibility. Fig.~\ref{fig:runs} shows the three pipelines on the same entity from the benchmark runs, the city of Antananarivo.

\begin{table}[!t]
\centering
\caption{The three pipelines for one entity with $m$ attributes to be filled ($k$: results per search, $B$: search budget per entity of P3).}
\label{tab:pipelines}
\scriptsize
\setlength{\tabcolsep}{3pt}
\renewcommand{\arraystretch}{1.05}
\begin{tabular}{@{}p{1.85cm}p{1.75cm}p{1.75cm}p{2.25cm}@{}}
\toprule
 & \textbf{P1 value} & \textbf{P2 record} & \textbf{P3 adaptive} \\
\midrule
Unit of retrieval & cell & entity & entity, then cell \\
Query & template per cell & template per entity & template, then LLM-written per attribute \\
Entity matching & query-aware & entity-only & by turn type \\
Cross-source derivation & yes & no & cell turns only \\
Termination & one pass & one pass & sufficiency or budget \\
Searches & $m$ & 1 & $1$ to $B$ \\
LLM calls & $\le 2m$ & $\le 2$ & $\le 3B-Q^E$ \\
\bottomrule
\end{tabular}
\end{table}

\subsection{Value-Wise Pipeline (P1)}
\label{sec:p1}

P1 treats table completion as a set of independent factual questions, such as \emph{who is the mayor of Antananarivo as of 2026?}, resembling a cell-by-cell reading of claim verification \cite{dmonte2026claim}. For every cell to be filled, P1 issues one search with a template \emph{cell query} that names the attribute, the entity and its type, and a time clause, retrieves the top $k$ passages, filters them by entity matching and extracts candidates with the \emph{cell template}. Every attribute thus receives its own sources, so a rarely stated attribute is not crowded out by those that dominate a profile page, and up to $k$ dedicated sources per cell can corroborate or outvote one another.

Entity matching runs in a \emph{query-aware} mode, so a page needed to answer the cell query is kept even if it describes another entity, such as the national capital for the attribute \emph{population exceeds national capital}. The cell template then allows a value to be derived across sources if they share a basis, that is, the same definition, scope and a comparable time. For instance, the populations of a city and of its capital, both for 2026, may come from different pages, and the derived value cites the sources it combines in its rationale.

\textbf{Example and expected behaviour.} For the mayor of Antananarivo, P1's five pages name two office holders, and fusion keeps the more recent one (Fig.~\ref{fig:runs}a). P1 should thus collect the most candidates per filled cell, which may work best for time-sensitive facts, where several current pages can outvote an outdated one. A template query names only the target entity, however, so facts about a second entity are retrieved only if they are covered by the search results, and the cost grows linearly with the number of cells to be filled.

\begin{figure*}[!t]
\centering
\begin{minipage}[t]{0.465\textwidth}\vspace{0pt}
\begin{tikzpicture}[
	font=\tiny,
	src/.style={draw=black!40, fill=black!4, rounded corners=1pt, anchor=west, text width=3.55cm, inner sep=1.5pt, minimum height=0.26cm},
	cand/.style={draw=black!40, fill=blue!8, rounded corners=1pt, anchor=west, text width=1.42cm, inner sep=1.5pt, minimum height=0.26cm},
	arr/.style={-{Stealth[length=1.3mm]}, semithick},
	rc/.style={draw=black!40, minimum width=0.98cm, text width=0.94cm, minimum height=0.5cm, align=center, inner sep=0.3pt},
	rh/.style={rc, fill=black!8, font=\tiny\bfseries, minimum height=0.36cm},
	rok/.style={rc, fill=green!14}, rbad/.style={rc, fill=red!14}
	]
	\node[anchor=west, font=\scriptsize\bfseries] at (0,0.42) {(a) P1, cell \emph{mayor}, then the full row};
	\node[draw=black!50, fill=green!10, rounded corners=1pt, anchor=north west, text width=7.69cm, inner sep=2pt] (q) at (0,0.22) {\textbf{Cell query:} ``Provide the mayor for the city Antananarivo as of 2026.'' \hfill \emph{query-aware matching}};
	\foreach \d/\r/\t/\v [count=\n] in {rfi.fr/0.87/2026-04-22/{F. Ralambomanana}, tanikomadagascar.com/0.05/2026-04-01/{F. Z. Rajonson}, lexpress.mg/0.48/2026-04-16/{F. Ralambomanana}, madagascartribune.com/0.03/2026-04-16/{F. Ralambomanana}, 2424.mg/0.54/2026-04-16/{F. Ralambomanana}} {
		\node[src] (s\n) at (0,{-0.45-0.31*(\n-1)}) {[S\n] \d \hfill \r\,$\cdot$\,\t};
		\node[font=\tiny, text=green!45!black, anchor=west, inner sep=0pt] at (3.72,{-0.45-0.31*(\n-1)}) {match};
		\node[cand] (c\n) at (4.42,{-0.45-0.31*(\n-1)}) {\v};
		\draw[arr] (4.27,{-0.45-0.31*(\n-1)}) -- (c\n.west);
	}
	\node[draw=black!50, fill=orange!14, rounded corners=1pt, align=center, text width=1.45cm, inner sep=2pt, anchor=east] (fu) at (7.83,-1.07) {\textbf{fusion:} most recent\\$\Rightarrow$ F.~Ralambo\-manana \checkmark};
	\foreach \n in {1,...,5} {\draw[arr] (c\n.east) -- (fu.west);}
	\foreach \h [count=\i from 0] in {country, {founding year}, continent, {pop. (M)}, density, mayor, {exceeds capital}, {GDP trend}} {\node[rh] at ({0.49+0.98*\i},-2.15) {\h};}
	\node[rok]  at (0.49,-2.6) {Madagascar\\{\color{black!55}5 cand.}};
	\node[rok]  at (1.47,-2.6) {1625\\{\color{black!55}6 cand.}};
	\node[rok]  at (2.45,-2.6) {Africa\\{\color{black!55}5 cand.}};
	\node[rbad] at (3.43,-2.6) {1.28\\{\color{black!55}out of tol.}};
	\node[rbad] at (4.41,-2.6) {14491\\{\color{black!55}out of tol.}};
	\node[rok]  at (5.39,-2.6) {Ralambo-\\manana};
	\node[rok]  at (6.37,-2.6) {false\\{\color{black!55}5 cand.}};
	\node[rok]  at (7.35,-2.6) {Increasing\\{\color{black!55}3 cand.}};
	\node[anchor=north west, inner sep=1pt] at (0,-2.88) {Full row: 8 searches, 16 LLM calls, 6 of 8 cells correct.};
\end{tikzpicture}
\end{minipage}\hfill
\begin{minipage}[t]{0.515\textwidth}\vspace{0pt}
\begin{tikzpicture}[
	font=\tiny,
	cl/.style={draw=black!30, minimum width=0.8cm, text width=0.76cm, minimum height=0.39cm, align=center, inner sep=0.3pt},
	hd/.style={cl, fill=black!8, font=\tiny\bfseries, minimum height=0.42cm},
	hit/.style={cl, fill=blue!8},
	no/.style={cl, text=black!30},
	ok/.style={cl, fill=green!14},
	bad/.style={cl, fill=red!14},
	src/.style={draw=black!30, fill=black!4, anchor=west, text width=1.72cm, minimum height=0.39cm, inner sep=0.5pt}
	]
	\node[anchor=west, font=\scriptsize\bfseries] at (0,0.62) {(b) P2, partial records of one entity search};
	\node[draw=black!50, fill=green!10, rounded corners=1pt, anchor=north west, text width=8.2cm, inner sep=2pt] at (0,0.42) {\textbf{Entity query:} ``Provide the following information about the city Antananarivo as of 2026: country, \ldots, country GDP per capita trend 2025--2026.'' \hfill \emph{entity-only matching}};
	\def\X{{2.2,3.02,3.84,4.66,5.48,6.30,7.12,7.94}}
	\foreach \h [count=\i from 0] in {country, {founding\\year}, {conti-\\nent}, {pop.\\(M)}, density, mayor, {exceeds\\capital}, {GDP\\trend}} {\pgfmathsetmacro{\x}{\X[\i]}\node[hd] at (\x,-0.38) {\h};}
	\newcommand{\row}[3]{\node[src] at (0,#1) {#2};
		\foreach \v [count=\i from 0] in {#3} {\pgfmathsetmacro{\x}{\X[\i]}\ifx\v\empty\node[no] at (\x,#1) {--};\else\node[hit] at (\x,#1) {\v};\fi}}
	\row{-0.82}{[S1] macrotrends.net}{Madag.,,,,,,,}
	\row{-1.21}{[S2] worldviewdata.com}{Madag.,1625,,{1.28\\(2018)},{14491\\(2018)},,false$^{*}$,}
	\row{-1.60}{[S3] worldstats.io}{Madag.,,,{1.35\\(2026)},,,false$^{*}$,}
	\row{-1.99}{[S4] ebsco.com}{Madag.,1610,,,,,false$^{*}$,}
	\row{-2.38}{[S5] worldfactbooks.com}{Madag.,,Africa$^{*}$,,,,false$^{*}$,}
	\node[src, fill=black!12, font=\tiny\bfseries] at (0,-2.8) {fused row (4 of 8)};
	\node[ok] at (2.2,-2.8) {Madag.}; \node[ok] at (3.02,-2.8) {1610}; \node[ok] at (3.84,-2.8) {Africa};
	\node[bad] at (4.66,-2.8) {1.35}; \node[bad] at (5.48,-2.8) {14491};
	\node[bad] at (6.30,-2.8) {empty}; \node[ok] at (7.12,-2.8) {false}; \node[bad] at (7.94,-2.8) {empty};
	\node[anchor=north west, text width=8.2cm, inner sep=1pt] at (0,-3.02) {Voting, with a reputation tiebreak for the founding year; most recent for population and density. $^{*}$derived within one page.};
\end{tikzpicture}
\end{minipage}
\par\vspace{5pt}
\begin{minipage}[t]{\textwidth}
\begin{tikzpicture}[
	font=\tiny,
	c/.style={draw=white, minimum width=0.7cm, minimum height=0.235cm, inner sep=0pt},
	E/.style={c, fill=blue!15}, C/.style={c, fill=orange!25}, S/.style={c, fill=green!22},
	tgt/.style={draw=black, thick, minimum width=0.7cm, minimum height=0.235cm, inner sep=0pt}
	]
	\node[anchor=west, font=\scriptsize\bfseries] at (0,0.62) {(c) P3, tag of each attribute before each search, and the generated queries of the cell turns};
	\def\dx{0.74} \def\xo{1.95} \def\dy{0.255}
	\foreach \t/\k [count=\x from 0] in {\#1/entity, \#2/entity, \#3/cell, \#4/cell, \#5/cell, \#6/cell, final/{}} {
		\node[font=\tiny\bfseries] at ({\xo+\dx*\x},0.27) {\t}; \node[font=\tiny\itshape, text=black!60] at ({\xo+\dx*\x},0.06) {\k};}
	\foreach \a [count=\y from 0] in {country (E), founding year (E), continent (E), {population (M, ts)}, {density (M, ts)}, {mayor (M, ts)}, exceeds capital (H), GDP trend (H)} {\node[anchor=west, inner sep=0pt] at (0,{-0.2-\dy*\y}) {\a};}
	\newcommand{\cellat}[3]{\node[#3] at ({\xo+\dx*#1},{-0.2-\dy*#2}) {#3};}
	\foreach \r in {0,1,3,6} {\cellat{0}{\r}{E} \foreach \x in {1,...,6} {\cellat{\x}{\r}{S}}}
	\cellat{0}{2}{E} \cellat{1}{2}{E} \cellat{2}{2}{C} \cellat{3}{2}{C} \cellat{4}{2}{C} \cellat{5}{2}{S} \cellat{6}{2}{S}
	\cellat{0}{4}{E} \cellat{1}{4}{E} \foreach \x in {2,...,5} {\cellat{\x}{4}{C}} \cellat{6}{4}{S}
	\cellat{0}{5}{E} \cellat{1}{5}{E} \cellat{2}{5}{C} \foreach \x in {3,...,6} {\cellat{\x}{5}{S}}
	\cellat{0}{7}{E} \cellat{1}{7}{E} \cellat{2}{7}{C} \cellat{3}{7}{C} \foreach \x in {4,...,6} {\cellat{\x}{7}{S}}
	\foreach \r in {0,...,7} {\node[tgt] at (\xo,{-0.2-\dy*\r}) {};}
	\foreach \r in {2,4,5,7} {\node[tgt] at ({\xo+\dx},{-0.2-\dy*\r}) {};}
	\node[tgt] at ({\xo+2*\dx},{-0.2-\dy*5}) {}; \node[tgt] at ({\xo+3*\dx},{-0.2-\dy*7}) {};
	\node[tgt] at ({\xo+4*\dx},{-0.2-\dy*2}) {}; \node[tgt] at ({\xo+5*\dx},{-0.2-\dy*4}) {};
	\foreach \v [count=\y from 0] in {Madagascar \checkmark, 1610 \checkmark, Africa \checkmark, 1.35 $\times$, 14490 $\times$, F.~Ralambomanana \checkmark, false \checkmark, Increasing \checkmark} {\node[anchor=west] at ({\xo+6*\dx+0.45},{-0.2-\dy*\y}) {\v};}
	\node[anchor=west, font=\tiny\bfseries] at ({\xo+6*\dx+0.45},0.27) {fused value};
	\node[draw=black!45, fill=orange!8, rounded corners=1pt, anchor=north west, text width=9.15cm, inner sep=2.5pt, align=left, font=\fontsize{6}{7.2}\selectfont] at (8.6,0.42) {%
		\textbf{\#3 mayor} (no candidates yet): ``Who is the current mayor governing the entire city of Antananarivo as of 2026, and what is their full name?'' $\rightarrow$ 5 candidates, incl.\ rfi.fr ($r{=}0.87$) $\Rightarrow$ sufficient\\[1pt]
		\textbf{\#4 GDP trend} (no candidates yet): ``Which country is Antananarivo in, what are that country's GDP per capita estimates for 2025 and 2026 on the same measurement basis, and does the percentage change indicate Increasing, Decreasing, or Stable \ldots?'' $\rightarrow$ worldometers.info ($r{=}0.85$), statista.com ($r{=}0.92$): Increasing, derived $\Rightarrow$ sufficient\\[1pt]
		\textbf{\#5 continent}: ``On which continent is the city of Antananarivo located?'' $\rightarrow$ 3 candidates $\Rightarrow$ sufficient\\[1pt]
		\textbf{\#6 density}: ``What is the latest available population density of Antananarivo city proper as of 2026 \ldots?'' $\rightarrow$ 3 candidates $\Rightarrow$ sufficient};
\end{tikzpicture}
\end{minipage}
\caption{The three pipelines on Antananarivo, a rarely searched city with all eight cells to be filled (benchmark run, unfilled-table setting). (a)~P1's five pages for the mayor name the interim mayor and her successor, and the \emph{most recent} resolver keeps the successor. The full row below shows every fused value with its number of candidates. (b)~P2's single search returns five pages, each yielding a partial record. No page states the mayor or the GDP trend. (c)~P3's two entity turns settle four attributes, and four cell turns with generated queries settle the rest (tags: E entity-level, C cell-level, S sufficient; framed: target of the search; E/M/H: difficulty; ts: time-sensitive). P1, P2 and P3 get 6, 4 and 6 of 8 cells right with 8, 1 and 6 searches.}
\label{fig:runs}
\end{figure*}

\subsection{Record-Wise Pipeline (P2)}
\label{sec:p2}

P2 follows the classical sequence of information extraction and data integration. It issues one \emph{entity query} that lists all attributes to be filled, and each of the $k$ retrieved pages yields the \emph{partial record} it states. Matching runs in an \emph{entity-only} mode, and extraction uses the \emph{record template}, which extracts all attributes in one call and grounds every value, including a derived one, in a single page. Sources retrieved to cover many attributes at once may differ in scope, date or definition, so combining facts across them risks comparing, for instance, a city-proper population with a metropolitan one. Fusion then reconciles the partial records attribute by attribute.

\textbf{Example and expected behaviour.} For Antananarivo, each of P2's five pages states part of the record, but none states the mayor or the GDP trend (Fig.~\ref{fig:runs}b). P2 thus casts a wide but shallow net. A single search for all attributes may miss even easy ones, and a multi-hop value is filled only if one page states every fact it needs. On the other hand, P2 should be the cheapest pipeline.

\subsection{Adaptive RAG Pipeline (P3)}
\label{sec:p3}

P1 and P2 commit to their retrieval before seeing any evidence, and a single pass is often insufficient for multi-step questions \cite{li2025towards}. Iterative retrieval lets a system judge when and what to retrieve next \cite{shao2023enhancing}, but unrestricted autonomy may lead to excessive tool calls, high and variable cost and limited reproducibility \cite{singh2025agentic, peeters2026webmall}. P3 therefore bounds its autonomy. It starts with P2's static sequence and adds targeted searches only for attributes whose evidence remains insufficient, with a fixed budget and an explicit stopping rule \cite{singh2025agentic}. Rules decide which action runs next and when to stop. The LLM decides only the content of a targeted query.

\textbf{Working memory and sufficiency.} For each entity, P3 keeps the number of searches issued and, per attribute, its candidates, the entity-level and cell-level queries that covered it and the domains that already supplied it. Let $\mathcal{C}_a$ be the candidates of attribute $a$, $r(c)$ the reputation of the source of candidate $c$ (see Section~\ref{sec:shared}), $y(c)$ the year of its timestamp and $\mathrm{ts}(a)$ whether $a$ is time-sensitive. P3 considers attribute $a$ as \emph{sufficient} if
\begin{equation}
|\mathcal{C}_a| \ge 3 \;\lor\; \max_{c \in \mathcal{C}_a} r(c) \ge 0.5 \;\lor\; \bigl(\mathrm{ts}(a) \land \max_{c \in \mathcal{C}_a} y(c) \ge 2025\bigr).
\label{eq:sufficiency}
\end{equation}
Three candidates give fusion a basis for consensus, a well-linked domain counts as authoritative, and a recent candidate may outweigh stale ones for a time-sensitive attribute. The criterion measures the support for an attribute rather than its correctness. It decides only when P3 stops searching, whereas the value itself is chosen by the attribute's fusion resolver, as in P1 and P2.

\textbf{Control.} Before every turn, a deterministic step tags each attribute as \emph{sufficient}, as \emph{entity-level} if fewer than $Q^E$ entity-level queries covered it, as \emph{cell-level} if fewer than $Q^C$ cell-level queries covered it, and as \emph{exhausted} otherwise. P3 stops when every tag is terminal or the budget of $B$ searches per entity is spent. Otherwise, it runs one \emph{entity turn} for all entity-level attributes if any exist, and else one \emph{cell turn} for a single cell-level attribute. An entity turn repeats P2’s sequence. The first one issues P2’s query and, through the retrieval cache, sees exactly P2’s sources, so P2 and P3 start from identical evidence, and an entity settled by its first turn costs the same searches and LLM calls as in P2. A second entity turn excludes the domains that already supplied a candidate value for an attribute, which broadens the pool of sources at the cost of one search. Cell turns prioritize attributes without candidates first, since only these would otherwise stay empty, and among equals easier ones first.

\textbf{Query generation.} A cell turn runs P1's sequence, with query-aware matching and the cell template, on a free-form query that the model writes after reviewing the queries already tried for the attribute. The model chooses between a multi-hop decomposition, which names every sub-fact so that one search can surface them together, and a direct lookup from a new angle. Three constraints keep the query evidence-seeking: it must not repeat an earlier query, must not embed facts that the model believes, such as the name of a country's capital, and must not name a website, which could steer retrieval towards the excluded reference sources.

\textbf{Example and expected behaviour.} For Antananarivo, the first entity turn settles four attributes, and subsequent cell turns target the mayor and GDP trend attributes, whose generated query names every sub-fact (Fig.~\ref{fig:runs}c). P3 is thus expected to gain on multi-hop attributes and to cost between P2 and P1. Its sufficiency rule may, however, accept a page that lags behind a change. The population, for instance, became sufficient through a single 2026 candidate from a weakly linked page.

\subsection{Shared Components}
\label{sec:shared}

\textbf{Input.} A table is given as a list of entities with any known values and a schema. Each attribute has a type (numerical, categorical, temporal or boolean), a target unit or format, a one-sentence description with the required conventions, a fusion resolver and a difficulty grade. The description fixes, for instance, that a population refers to the city proper or that a founding year is a bare year, so that extraction can normalize candidate values to a single form.

\textbf{Web retrieval.} All pipelines access the web only through the Exa search API,\footnote{\url{https://exa.ai}} which ranks pages by the meaning of a query and returns the top $k$ passages with a publication date. Template queries are built by rules as full sentences from the attribute, the entity and its type, a time clause such as \emph{as of 2026} and, when known values exist, a disambiguation suffix with up to three of them. Every search excludes the domains from which the ground truth was compiled (Section~\ref{sec:bench}), and search results are cached, so every run is repeatable on its own evidence. Each source receives a reputation $r \in [0,1]$ from its domain's Open PageRank score,\footnote{\url{https://keywordseverywhere.com/openpagerank}} a proxy for link authority, not for correctness.

\textbf{Entity matching.} After every search, one LLM call receives the entity's name, type and known values together with the retrieved passages and labels each source as referring to the target (\emph{match}), positively identifying a different entity (\emph{conflict}) or not mentioning it (\emph{no signal}), with a confidence. Only a conflict with a confidence of at least $\tau$ removes the source. Keeping a page that does not mention the entity is cheap, since extraction cannot use values the page does not state, whereas discarding a relevant page of a rare entity is costly.

\textbf{Extraction.} A second LLM call reads the admitted sources and returns, as JSON, the candidates of every source for the attributes to be filled, each with a value, unit, timestamp and rationale. The prompt gives each attribute's type, unit or format and description from the schema, a few-shot example, and four rules: extract what answers the attribute's definition, normalise the value to the target unit and format, use evidence only, never world knowledge or estimates, and derive a value only when every needed fact is stated and the computation is deterministic, such as arithmetic or a comparison. The model cites only the number of the source block, so URL and reputation are attached from the retrieval result and every cited source was actually retrieved. Matching and extraction share a prompt prefix, so the second read of the sources can be served from the provider's input cache. All prompts and few-shot examples are available in the repository.\footnote{\repourl}

\textbf{Fusion and trace.} Fusion is implemented as code, since LLM-based conflict resolution tends to over-trust less credible sources \cite{ge2025resolving}. It uses the PyDI data integration framework,\footnote{\url{https://github.com/wbsg-uni-mannheim/PyDI}} which treats the candidates of an entity as records from different sources and fuses them attribute by attribute. Each attribute uses one resolver, either voting, median, average, maximum, minimum or \emph{most recent}, which selects the latest dated claim, makes an attribute time-sensitive and runs outside PyDI. Ties are broken by reputation and then by timestamp, and a cell without candidates remains empty. Every fused value is then cast to the type and format of its attribute, and a value that cannot be cast is kept as a cast error, which lowers schema validity. The run trace stores the candidates, resolver, winning source and rationale of every cell, so each value remains connected to its evidence.

\textbf{Implementation.} \fw{} is implemented in Python. The stages exchange typed Pydantic models, P3's control loop is a LangGraph state graph, and fusion uses PyDI. Exa was used in its \emph{auto} mode with highlights and without a date filter. All LLM stages used \llmname{} through the OpenAI API with fixed prompts and few-shot examples.

\section{The \bench{} Benchmark}
\label{sec:bench}

\bench{} is designed to examine how the unit and adaptivity of retrieval affect table completion. It stratifies entities by their web coverage into head, mid and tail entities, to vary how much evidence exists, and attributes by their difficulty, from direct lookups to multi-hop comparisons, to vary how hard the evidence is to retrieve and thus how much a targeted search may help. The two dimensions are crossed, so that their effects can be examined separately. To our knowledge, existing table-filling benchmarks do not stratify along these dimensions. WikiTabGen measures what models remember about Wikipedia tables \cite{berkovitch2025generating}, and WideSearch and DeepWideSearch combine entity discovery with filling and restrict their ground truth to facts that are stable over time \cite{wong2026widesearch, lan2025deepwidesearch}. \bench{} instead provides the entities up front, so that only table completion is tested, and includes facts that change over time, so that values must be retrieved and integrated rather than recalled from memory.

\textbf{Datasets and entities.} \bench{} has three datasets of 50 entities and eight attributes each, 1{,}200 cells in total (Tables~\ref{tab:datasets} and~\ref{tab:attributes}). Each entity type stresses a different part of the task. \emph{Products} are smartphones, whose specifications appear in varying units and levels of detail, which stresses extraction, normalisation and fusion, and whose predecessors provide second entities. \emph{Cities} offer many namesakes, several defensible readings of the same attribute and facts that change, which stresses entity matching and recency. \emph{Athletes} of the 2026 Winter Olympics stress retrieval, since their results postdate the training data of many current models.

\begin{table}[!t]
\centering
\caption{The three datasets. Coverage tiers are set by the average monthly Wikipedia page views (June 2025 to May 2026) or, for phones, by the hit count of the model page on GSMArena.}
\label{tab:datasets}
\scriptsize
\setlength{\tabcolsep}{2.5pt}
\renewcommand{\arraystretch}{1.08}
\begin{tabular}{@{}p{1.4cm}p{2.07cm}p{2.33cm}p{2.07cm}@{}}
\toprule
 & \textbf{Product} & \textbf{City} & \textbf{Athlete} \\
\midrule
Entities from & GSMArena & Wikipedia & Olympic results \\
Head / mid / tail & $\ge$2.5M / $\ge$100k / $<$100k hits & $\ge$100k / $\ge$50k / $<$50k views & $\ge$30k / $\ge$2k / $<$2k views \\
Ground truth & GSMArena, Wikipedia & Wikipedia, municipal sites, IMF, World Population Review & Olympic results, Wikipedia \\
Excluded domains & \texttt{gsmarena.com} & \texttt{imf.org},\newline \texttt{worldpopulation}\-\newline\texttt{review.com} & \texttt{olympics.com} \\
Main challenge & units, identifier granularity, predecessors & namesakes, city proper vs.\ metro area, changing facts & results after model cut-offs, changing nationality \\
\bottomrule
\end{tabular}
\end{table}

Entities are stratified by web coverage into 20 head, 20 mid and 10 tail entities. For cities and athletes, coverage is measured by page views as in PopQA \cite{mallen2023not}, and phones are tiered by the hit count of their model page, with the thresholds set per dataset so that each tier received its quota. Within each tier, entities were chosen by hand for diversity and to include cases that exercise specific stages. The cities include small namesakes of large cities (Berlin, New Hampshire, Paris, Texas, and Milan, Tennessee), city-states (Singapore, Monaco, Vatican City), a transcontinental city (Istanbul) and cities whose population differs strongly between city proper and metropolitan area (Tokyo, Mumbai). The phones include regional versions of one model, variants with different specifications, shared name prefixes (iPhone~12, 12~Pro and 12~Pro~Max) and models without a direct predecessor. The athletes include changes of sporting nationality, Individual Neutral Athletes and a sport new in 2026.

\begin{table}[!t]
\centering
\caption{Attributes of \bench{} by difficulty. Hard attributes are comparisons (C) or bridge comparisons (B) that need facts about a second entity. Time-sensitive attributes are marked with $^{\dagger}$.}
\label{tab:attributes}
\scriptsize
\setlength{\tabcolsep}{2.5pt}
\renewcommand{\arraystretch}{1.08}
\begin{tabular}{@{}p{0.95cm}p{2.15cm}p{2.25cm}p{2.5cm}@{}}
\toprule
 & \textbf{Easy} & \textbf{Medium} & \textbf{Hard} \\
\midrule
Product & launch OS, battery capacity, screen size & chipset, GPU, GPU designer & larger screen than predecessor (B), battery difference from predecessor (B) \\
\addlinespace
City & country, founding year, continent & population$^{\dagger}$, population density$^{\dagger}$, mayor$^{\dagger}$ & population exceeds national capital (C), country GDP per capita trend 2025--26 (B) \\
\addlinespace
Athlete & represented country, sport, birth date & Olympic appearances, medals won, represents birth country & medal change since previous Games (B), country ranked above host (B) \\
\bottomrule
\end{tabular}
\end{table}

\textbf{Attributes.} Attributes are stratified by difficulty into three easy, three medium and two hard attributes. Together they cover four data types (numerical, categorical, temporal and boolean), single and multiple true values, and both stable and changing facts. Easy attributes have a single, stable answer found by direct lookup, as in SimpleQA and PopQA \cite{wei2024measuring, mallen2023not}. Medium attributes are stated by fewer sources, may change over time or need one step of inference, such as the company that designed a smartphone’s GPU. Hard attributes correspond to comparison and bridge-comparison questions of multi-hop QA \cite{yang2018hotpotqa, ho2020constructing}. A comparison contrasts a property of two entities, and a bridge comparison first identifies a second entity, such as the predecessor of a phone or the host nation of the Games, and then compares. Their value is rarely stated on a page about the entity, so a single retrieval pass is expected to miss part of the evidence. Difficulty and coverage are crossed, so that every coverage tier contains all difficulty levels in the same proportions within each domain. Population, density and mayor are resolved by \emph{most recent} and are thus time-sensitive, whereas Olympic appearances and medals are resolved by their maximum, since a page written during the Games can only undercount them. The founding year is easy by its reasoning but was included as a fusion challenge, since many cities have several dates that can each be called their founding. Each attribute description fixes the conventions that a difference in granularity might otherwise turn into a conflict, such as the designer rather than the manufacturer of a GPU or the city proper rather than the metropolitan area.

\textbf{Ground truth.} One ground-truth table per dataset was compiled from the sources in Table~\ref{tab:datasets}, normalised to the schema and re-checked for recent changes shortly before the runs. A cell holds a value, a set of accepted alternatives or a null. Alternatives cover lexical variants (Adreno 850 and Qualcomm Adreno 850), levels of a hierarchy (Scotland and the United Kingdom for Dundee) and multiple truths (the two continents of Istanbul). An alternative must appear in a primary or reference source, and the line runs between a different form of a fact, which is accepted, and a different fact, such as a loss of precision, which is not. A null states that no value exists, as for the medal change of a debutant or the GDP trend of Monaco, for which the reference publishes no estimate, and tests whether a pipeline leaves the cell empty instead of fabricating a value \cite{chen2024benchmarking}. In the unfilled-table setting, 24 of the 1{,}200 cells are null. Every search excludes \texttt{wikipedia.org}, \texttt{wikidata.org} and \texttt{wikimedia.org}, together with the dataset-specific domains of Table~\ref{tab:datasets}. Since the most authoritative sources are absent by design, values have to be found on and integrated from secondary pages.

\textbf{Input conditions.} We evaluate the RAG pipelines under two input conditions. In the unfilled-table setting, only the entity names and the schema are provided, and all attribute values must be retrieved. In the partially filled-table setting, 50\% of the attribute values are provided as input, allowing the pipelines to use these known values when retrieving the remaining values. Cells are masked from ground truth at random with a fixed seed within each of the nine strata of coverage tier and difficulty, so that the prefill rate cannot confound either dimension, and a prefilled null is given as a confirmed absence.

\section{Experimental Setup}
\label{sec:setup}

\textbf{Runs and rounds.} A \emph{run} executes one pipeline on one dataset under one input type. Round~1, the main round, comprises 18 runs over all pipelines, datasets and both input types, which gives each pipeline 1{,}800 evaluated cells, 34 of them null. Rounds~2 and~3 repeat the nine unfilled-table runs, which carry the main comparison, to test the robustness of the whole framework end to end. Before each round, the retrieval and reputation caches were emptied, so that every round saw the web at its own time, and within a round the three pipelines of a dataset ran on the same day. All searches were made in October 2026.

\textbf{Parameters.} All runs set the number of results per search to $k = 5$, in line with findings that more retrieved context did not raise accuracy in retrieval-augmented imputation \cite{shi2025data} and that deep research agents can suffer from over-retrieval \cite{huang2025deep}. P3 may issue at most $B = 6$ searches per entity, with $Q^E = 2$ entity-level and $Q^C = 2$ cell-level queries per attribute, so it makes at most 16 LLM calls per entity. Entity matching removes a source only for a conflict with a confidence of at least $\tau = 0.6$. All constants were fixed before the benchmark runs and are identical for every dataset.

\textbf{Reporting.} Results are reported descriptively for round~1 unless stated otherwise. Run-level metrics are averaged over datasets without weighting. Variation is given as the standard deviation over rounds~1 to~3, and where two pipelines are compared on the same cells, we give the number of cells solved by only one of them. Cost is estimated at list prices, with searches at \$0.007 each. Round~1 cost \$72 in total, of which \$23 were searches, and took 13.8 hours.

\textbf{Metrics.} We organize the evaluation metrics into groups, drawing inspiration from MaDI-Bench \cite{steiner2026madi}. All metrics are computed by code from the run traces and restricted to the cells to be filled. No LLM acts as a judge. \emph{Output density} is the share of these cells that received a value, and, for partially filled tables, the \emph{density gain} its increase over the input, measured on the whole table. \emph{Schema validity} is the share of filled cells that could be cast to the type and format of their attribute, which shows how far extraction followed the schema. \emph{Cell accuracy} is computed over the cells with a non-null reference. For each attribute, it is the share of these cells that are filled correctly, where an empty cell counts as wrong, and the shares are averaged without weighting, so that every attribute counts equally regardless of its number of null cells. Cells with a null reference are evaluated separately by the outcomes. Stratified results instead report the share of correct cells pooled over each slice. Correctness is decided by type. Categorical values must match exactly after case folding, booleans after coercion from forms such as \emph{yes/no}, dates as exact strings and static numbers at the precision of the reference. The time-sensitive population and density must lie within a relative tolerance of the reference \cite{ritze2016profiling}, which we set to 5\%. The \emph{fully-correct rate} is the share of entities whose every cell to be filled is correct, counting an empty null cell as correct. Each cell further falls into one outcome, a correct or incorrect fill, an incorrect or correct null, or a hallucination of a value where the reference is null. From these, we report the \emph{precision of filled cells}, which separates how often a pipeline finds a value from how often a value it commits to is right, the \emph{null recall}, that is, the share of null cells left empty, and the \emph{null precision}, the share of empty cells whose reference is null. \emph{Cost} comprises the LLM calls at the provider's token prices and the searches at the API's list price, and is also reported per filled cell.

\section{Results and Discussion}
\label{sec:results}

This section first compares the pipelines overall (RQ1, Section~\ref{sec:res-overall}), then by difficulty, coverage and input type (RQ2, Section~\ref{sec:res-strat}), and finally traces the failing cells to their stages and causes (Section~\ref{sec:res-errors}).

\subsection{Overall Comparison}
\label{sec:res-overall}

\begin{table*}[!t]
\centering
\caption{Results per dataset, input type and pipeline in round~1. Unfilled-table: all 400 cells per dataset, Partially filled-table: 200 cells. Mean: unweighted mean over the datasets. Bold: best pipeline per dataset and input type where a direction is meaningful.}
\label{tab:main}
\scriptsize
\setlength{\tabcolsep}{1.9pt}
\resizebox{\textwidth}{!}{%
\begin{tabular}{@{}l@{\hspace{6pt}}rrr@{\hspace{6pt}}rrr@{\hspace{10pt}}rrr@{\hspace{6pt}}rrr@{\hspace{10pt}}rrr@{\hspace{6pt}}rrr@{\hspace{10pt}}rrr@{\hspace{6pt}}r@{\hspace{8pt}}r@{\hspace{8pt}}r@{}}
\toprule
 & \multicolumn{6}{c}{\textbf{Athlete}} & \multicolumn{6}{c}{\textbf{City}} & \multicolumn{6}{c}{\textbf{Product}} & \multicolumn{6}{c}{\textbf{Mean}} \\
\cmidrule(lr){2-7} \cmidrule(lr){8-13} \cmidrule(lr){14-19} \cmidrule(lr){20-25}
 & \multicolumn{3}{c}{Unfilled-table} & \multicolumn{3}{c}{Partially filled-table} & \multicolumn{3}{c}{Unfilled-table} & \multicolumn{3}{c}{Partially filled-table} & \multicolumn{3}{c}{Unfilled-table} & \multicolumn{3}{c}{Partially filled-table} & \multicolumn{3}{c}{Unfilled-table} & \multicolumn{3}{c}{Partially filled-table} \\
\cmidrule(lr){2-4} \cmidrule(lr){5-7} \cmidrule(lr){8-10} \cmidrule(lr){11-13} \cmidrule(lr){14-16} \cmidrule(lr){17-19} \cmidrule(lr){20-22} \cmidrule(lr){23-25}
\textbf{Metric} & P1 & P2 & P3 & P1 & P2 & P3 & P1 & P2 & P3 & P1 & P2 & P3 & P1 & P2 & P3 & P1 & P2 & P3 & P1 & P2 & P3 & P1 & P2 & P3 \\
\midrule
\multicolumn{25}{@{}l}{\textit{Coverage (\%)}} \\
\quad Output density & 93.2 & 85.0 & \textbf{95.5} & 93.0 & 85.5 & \textbf{96.5} & 87.8 & 58.0 & \textbf{90.8} & 86.0 & 63.0 & \textbf{93.5} & 82.8 & 72.2 & \textbf{90.0} & 82.5 & 70.5 & \textbf{93.0} & 87.9 & 71.7 & \textbf{92.1} & 87.2 & 73.0 & \textbf{94.3} \\
\quad Density gain & -- & -- & -- & 46.5 & 42.8 & \textbf{48.2} & -- & -- & -- & 43.0 & 31.5 & \textbf{46.8} & -- & -- & -- & 41.2 & 35.2 & \textbf{46.5} & -- & -- & -- & 43.6 & 36.5 & \textbf{47.2} \\
\quad Fusion ratio & 89.0 & 80.9 & 75.7 & 87.1 & 80.7 & 77.7 & 90.6 & 71.1 & 78.0 & 85.5 & 72.2 & 75.4 & 83.4 & 82.0 & 83.3 & 88.5 & 85.8 & 86.0 & 87.7 & 78.0 & 79.0 & 87.0 & 79.6 & 79.7 \\
\addlinespace[2pt]
\multicolumn{25}{@{}l}{\textit{Consistency (\%)}} \\
\quad Schema validity & 100.0 & 100.0 & 100.0 & 100.0 & 100.0 & 100.0 & 99.7 & 99.6 & 99.7 & 100.0 & 99.2 & 99.5 & 100.0 & 100.0 & 100.0 & 100.0 & 100.0 & 100.0 & 99.9 & 99.9 & 99.9 & 100.0 & 99.7 & 99.8 \\
\addlinespace[2pt]
\multicolumn{25}{@{}l}{\textit{Correctness (\%)}} \\
\quad Cell accuracy & 96.4 & 88.5 & \textbf{98.8} & 95.4 & 87.4 & \textbf{98.9} & 76.9 & 51.5 & \textbf{82.1} & 77.4 & 56.0 & \textbf{84.3} & 82.1 & 71.2 & \textbf{88.7} & 81.1 & 69.4 & \textbf{90.0} & 85.1 & 70.4 & \textbf{89.9} & 84.6 & 70.9 & \textbf{91.0} \\
\quad Fully-correct rate & 74.0 & 8.0 & \textbf{90.0} & 81.6 & 51.0 & \textbf{95.9} & 10.0 & 2.0 & \textbf{24.0} & 32.7 & 18.4 & \textbf{51.0} & 24.0 & 12.0 & \textbf{54.0} & 51.0 & 28.6 & \textbf{69.4} & 36.0 & 7.3 & \textbf{56.0} & 55.1 & 32.7 & \textbf{72.1} \\
\quad Null precision & 51.9 & 23.3 & \textbf{77.8} & 42.9 & 20.7 & \textbf{85.7} & 4.1 & 1.2 & \textbf{5.4} & \textbf{3.6} & 1.4 & 0.0 & 11.6 & 7.2 & \textbf{20.0} & 8.6 & 5.1 & \textbf{21.4} & 22.5 & 10.6 & \textbf{34.4} & 18.3 & 9.0 & \textbf{35.7} \\
\quad Null recall & 100 & 100 & 100 & 100 & 100 & 100 & 100 & 100 & 100 & 100 & 100 & 0 & 100 & 100 & 100 & 100 & 100 & 100 & 100 & 100 & 100 & 100 & 100 & 67 \\
\addlinespace[2pt]
\multicolumn{25}{@{}l}{\textit{Efficiency}} \\
\quad Cost (USD) & 8.26 & \textbf{1.72} & 4.59 & 4.16 & \textbf{1.37} & 2.84 & 7.71 & \textbf{1.57} & 6.61 & 3.76 & \textbf{1.22} & 3.87 & 7.68 & \textbf{1.55} & 6.27 & 3.77 & \textbf{1.22} & 4.09 & 7.88 & \textbf{1.61} & 5.82 & 3.90 & \textbf{1.27} & 3.60 \\
\quad Tokens (M) & 2.47 & \textbf{0.47} & 1.41 & 1.28 & \textbf{0.40} & 0.90 & 2.07 & \textbf{0.46} & 2.09 & 1.00 & \textbf{0.35} & 1.14 & 2.10 & \textbf{0.42} & 1.80 & 1.04 & \textbf{0.34} & 1.17 & 2.21 & \textbf{0.45} & 1.77 & 1.11 & \textbf{0.36} & 1.07 \\
\quad Searches & 400 & \textbf{50} & 177 & 200 & \textbf{49} & 114 & 400 & \textbf{50} & 271 & 200 & \textbf{49} & 172 & 400 & \textbf{50} & 256 & 200 & \textbf{49} & 178 & 400 & \textbf{50} & 235 & 200 & \textbf{49} & 155 \\
\quad Runtime (h) & 1.46 & \textbf{0.36} & 0.95 & 0.69 & \textbf{0.24} & 0.54 & 1.56 & \textbf{0.34} & 1.62 & 0.63 & \textbf{0.22} & 0.74 & 1.14 & \textbf{0.35} & 1.24 & 0.64 & \textbf{0.23} & 0.88 & 1.39 & \textbf{0.35} & 1.27 & 0.65 & \textbf{0.23} & 0.72 \\
\quad Cost/filled cell (ct) & 2.21 & \textbf{0.51} & 1.20 & 2.23 & \textbf{0.80} & 1.47 & 2.20 & \textbf{0.67} & 1.82 & 2.19 & \textbf{0.96} & 2.07 & 2.32 & \textbf{0.54} & 1.74 & 2.29 & \textbf{0.86} & 2.20 & 2.24 & \textbf{0.57} & 1.59 & 2.24 & \textbf{0.88} & 1.91 \\
\quad Runtime/filled cell (s) & 14.1 & \textbf{3.8} & 8.9 & 13.3 & \textbf{5.1} & 10.0 & 16.0 & \textbf{5.3} & 16.0 & 13.2 & \textbf{6.2} & 14.2 & 12.4 & \textbf{4.3} & 12.4 & 14.0 & \textbf{5.9} & 17.1 & 14.2 & \textbf{4.5} & 12.5 & 13.5 & \textbf{5.7} & 13.8 \\
\quad Cache hit rate & 39.6 & 40.3 & 39.8 & 40.2 & 40.5 & 40.0 & 33.7 & 38.5 & 36.4 & 33.4 & 34.9 & 33.5 & 29.6 & 32.8 & 28.5 & 31.6 & 32.4 & 29.9 & 34.3 & 37.2 & 34.9 & 35.1 & 35.9 & 34.5 \\
\bottomrule
\end{tabular}}
\end{table*}

\textbf{Correctness.} P3 is the most accurate pipeline on every dataset and under both input types (Table~\ref{tab:main}). In the unfilled-table setting, it reaches a mean cell accuracy of 89.9\%, against 85.1\% for P1 and 70.4\% for P2, and fills 92.1\% of the cells, against 87.9\% and 71.7\%. The paired comparison confirms that the accuracy advantage is distributed across a substantial number of cells. Of the 1{,}176 unfilled-table setting cells with a non-null reference, P3 solves 90 that P1 does not, and P1 solves 35 that P3 does not. Against P2, the split is 233 to 5. The gap is largest on the strictest measure, as P3 gets every cell of an entity right for 56.0\% of the entities, P1 for 36.0\% and P2 for 7.3\%. Since a single wrong or missing cell spoils a row, this rate is particularly sensitive to failures on the two hard attributes. The city dataset, with several time-sensitive, multi-truth and multi-hop attributes, is the hardest for every pipeline. It also exposes the limit of P2's wide net, which leaves 42\% of the city cells empty.

\begin{table}[!t]
\centering
\caption{Robustness over rounds 1--3 (unfilled-table setting, fresh retrieval per round): mean $\pm$ standard deviation (\%).}
\label{tab:robust}
\footnotesize
\setlength{\tabcolsep}{4pt}
\begin{tabular}{@{}llrrr@{}}
\toprule
 & & \textbf{Athlete} & \textbf{City} & \textbf{Product} \\
\midrule
Output & P1 & 93.9\,$\pm$\,0.6 & 87.7\,$\pm$\,0.1 & 85.8\,$\pm$\,2.6 \\
density & P2 & 85.0\,$\pm$\,0.0 & 65.1\,$\pm$\,6.2 & 72.5\,$\pm$\,0.7 \\
 & P3 & \textbf{95.8}\,$\pm$\,0.4 & \textbf{93.1}\,$\pm$\,2.1 & \textbf{91.2}\,$\pm$\,1.0 \\
\addlinespace
Cell & P1 & 97.0\,$\pm$\,0.5 & 77.1\,$\pm$\,0.1 & 84.0\,$\pm$\,1.9 \\
accuracy & P2 & 88.4\,$\pm$\,0.1 & 57.8\,$\pm$\,5.4 & 70.2\,$\pm$\,0.9 \\
 & P3 & \textbf{99.1}\,$\pm$\,0.4 & \textbf{83.5}\,$\pm$\,1.5 & \textbf{87.9}\,$\pm$\,0.8 \\
\addlinespace
Fully- & P1 & 77.3\,$\pm$\,3.1 & 8.0\,$\pm$\,2.0 & 25.3\,$\pm$\,2.3 \\
correct & P2 & 8.0\,$\pm$\,0.0 & 1.3\,$\pm$\,1.2 & 10.7\,$\pm$\,2.3 \\
rate & P3 & \textbf{92.7}\,$\pm$\,3.1 & \textbf{26.0}\,$\pm$\,2.0 & \textbf{44.7}\,$\pm$\,8.1 \\
\bottomrule
\end{tabular}
\end{table}

\textbf{Robustness.} With fresh retrieval in every round, P3 had the highest cell accuracy, output density and fully-correct rate in every round and on every dataset, that is in all 27 combinations (Table~\ref{tab:robust}). The standard deviation of cell accuracy over rounds~1 to~3 stays below two points for P1 and P3 and reaches 5.4 points for P2 on the city dataset, whose single entity query seems most exposed to a change in the top five results. Since the three pipelines of a round searched the web on the same day, P3's advantage seems to stem from how it spends its searches rather than from fresher evidence. An earlier test round on the athlete dataset, with a retrieval cache filled ten weeks before round~1, suggests that the age of the evidence can matter as much. P1 reached 87.8\% there, against 96.4--97.4\% in rounds~1 to~3, mostly through the host-country ranking (18\% against 76--84\%), possibly because federations and statistics sites update their pages before the new winter competing season.

\begin{table}[!t]
\centering
\caption{Outcome of every evaluated cell, round~1, pooled over datasets (counts). CF/IF: correct/incorrect fill, IN/CN: incorrect/correct null, H: hallucination, Prec.: precision of filled cells (\%).}
\label{tab:outcomes}
\footnotesize
\setlength{\tabcolsep}{4.2pt}
\begin{tabular}{@{}llrrrrrr@{}}
\toprule
 & \textbf{Input} & \textbf{CF} & \textbf{IF} & \textbf{IN} & \textbf{CN} & \textbf{H} & \textbf{Prec.} \\
\midrule
P1 & Unfilled  & 1{,}003 & 52 & 121 & 24 & 0 & 95.1 \\
   & Partial & 501 & 22 & 67 & 10 & 0 & 95.8 \\
\addlinespace[1pt]
P2 & Unfilled  & 830 & 31 & 315 & 24 & 0 & 96.4 \\
   & Partial & 420 & 18 & 152 & 10 & 0 & 95.9 \\
\addlinespace[1pt]
P3 & Unfilled  & 1{,}058 & 47 & 71 & 24 & 0 & 95.7 \\
   & Partial & 538 & 27 & 25 & 9 & 1 & 95.2 \\
\bottomrule
\end{tabular}
\end{table}

\textbf{Precision and empty cells.} Table~\ref{tab:outcomes} breaks every evaluated cell down into its outcome. Of the cells they fill, all pipelines are right in 95.1--96.4\% of the cases, and in round~1, 101 of the 102 null cells stayed empty. Rounds~2 and~3 filled 3 and 5 of their 72 null cells, mostly the GDP trend of Monaco and Vatican City from aggregator pages whose estimates the reference does not recognise. When a pipeline leaves a cell empty, however, the cell usually had an answer. Under unfilled-table setting, P2 leaves 26.8\% of the answerable cells empty, P1 10.3\% and P3 6.0\%, while incorrect fills are rare and similar for all pipelines (2.6--4.4\%). Of the 121 cells that P1 left empty although they had an answer, P3 filled 66 correctly and none wrongly. The pipelines thus differ by almost twenty points in accuracy at about the same precision, mostly through empty cells. The evidence-only extraction rules appear to support negative rejection in all pipelines, whereas finding evidence for answerable cells depends on the workflow.

\textbf{Efficiency.} P2 is by far the cheapest pipeline, at about a fifth of P1's cost. P1 is the most expensive, with one search and up to two LLM calls per cell, at \$23.65 for the three unfilled tables, of which searches make up 36\%. P3 issues 41\% fewer searches than P1 (704 against 1{,}200) and costs 26\% less (\$17.46) while filling more cells correctly. The saving holds in rounds~2 and~3, where P3 costs 23--24\% less than P1. In the partially filled-table setting, P3's margin narrows, since fewer cells share its entity-level searches while each cell turn still costs three LLM calls. That the adaptive pipeline is both cheaper and more accurate than the exhaustive one runs against the usual trade-off between agency and cost \cite{singh2025agentic}. P3 spends searches only where evidence is missing, a form of budget-aware retrieval advocated in \cite{li2025towards}, whereas P1 spends one on every cell. The shared prompt prefix served 34.9\% of all input tokens from the cache.

\subsection{Difficulty, Coverage and Input Type}
\label{sec:res-strat}

\begin{table}[!t]
\centering
\caption{Cell accuracy (\%) by attribute difficulty, attribute type and entity coverage, round~1, pooled over datasets and input types, over cells with a non-null reference. Med.: medium, cat.: categorical, num.: numerical, temp.: temporal, bool.: boolean. $n$: evaluated cells per pipeline, nulls included. Bold: best per slice.}
\label{tab:strat}
\scriptsize
\setlength{\tabcolsep}{2.2pt}
\begin{tabular}{@{}l ccc@{\hspace{5pt}}cccc@{\hspace{5pt}}ccc@{}}
\toprule
 & \multicolumn{3}{c}{\textbf{Difficulty}} & \multicolumn{4}{c}{\textbf{Attribute type}} & \multicolumn{3}{c}{\textbf{Entity coverage}} \\
\cmidrule(lr){2-4} \cmidrule(lr){5-8} \cmidrule(l){9-11}
 & easy & med. & hard & cat. & num. & temp. & bool. & head & mid & tail \\
\midrule
P1 & 97.2 & 88.6 & 60.1 & 89.1 & 85.5 & \textbf{98.0} & 67.9 & 85.7 & 85.8 & 82.7 \\
P2 & 87.7 & 81.8 & 25.5 & 73.0 & 81.4 & 78.3 & 40.9 & 71.2 & 71.2 & 69.1 \\
P3 & \textbf{98.5} & \textbf{91.7} & \textbf{75.0} & \textbf{94.1} & \textbf{89.4} & 96.1 & \textbf{80.1} & \textbf{93.1} & \textbf{90.8} & \textbf{84.1} \\
\midrule
$n$ & 675 & 675 & 450 & 747 & 598 & 152 & 303 & 720 & 720 & 360 \\
\bottomrule
\end{tabular}
\end{table}

\textbf{Attribute difficulty.} Accuracy falls from easy to hard attributes for every pipeline and in every dataset (Table~\ref{tab:strat}). The pipelines differ little on easy and medium attributes and diverge on hard ones, where P3's advantage is concentrated. Of the 90 unfilled-table setting cells that P3 solves and P1 does not, 47 belong to a hard attribute. On hard attributes, the pipelines rarely fill a cell with an incorrect value and instead leave it empty, in 89\%, 99\% and 87\% of their hard failures for P1, P2 and P3. Failures on hard attributes thus appear to stem mainly from missing evidence rather than from misreading it, since their answer must be assembled from facts about a second entity. The GDP trend of a city's country is right in 69\% of the unfilled-table setting cells for P3, 33\% for P1 and 2\% for P2, and the ranking of an athlete's country above the host nation in 92\%, 76\% and 8\%. Neither fact is stated on a page about the entity, and P3's free-form queries name every sub-fact explicitly, as in \emph{``Which country did Alysa Liu represent at the 2026 Winter Olympics, which country hosted those Games, and did her country finish above the host country in the final medal table ranked by gold medals first?''} Where the second entity is itself hard to pin down, such as a phone's predecessor or the city-proper population of a capital, P3's gain over P1 is small or absent. P2's low accuracy on hard attributes may partly reflect its record template, which allows derivation only from facts on one page.

\textbf{Attribute type and reasoning.} Direct lookups and inference attributes are solved well by P1 and P3 (93.1\% and 94.4\% for direct lookups, 91.8\% and 98.7\% for inference), while accuracy drops on comparisons (59.2\% and 63.2\%) and bridge comparisons (60.3\% and 77.6\%), where the gap between P1 and P3 is largest. Among the attribute types (Table~\ref{tab:strat}), boolean attributes are the weakest type for every pipeline (67.9\%, 40.9\% and 80.1\% for P1, P2 and P3). This seems to reflect difficulty rather than type, since three of the four boolean attributes are comparisons. Temporal attributes, although compared as exact strings, are among the most accurate for P1 and P3 (98.0\% and 96.1\%), and their remaining errors are mostly years of another founding event.

\textbf{Where P3 is behind.} On a few easy and medium attributes, P1 is ahead in round~1, most clearly on the mayor (94\% against 82\%). A mayor can change at any time, and even reputable pages may lag behind. A candidate from a reputable or recent source makes such an attribute sufficient by \eqref{eq:sufficiency}, so P3 rarely reaches a targeted query for it. Of the eight mayor cells that P1 answered correctly and P3 did not, seven never received a free-form query. P1, by contrast, collects about four candidates per mayor cell from sources retrieved for that cell alone, which can outvote a lagging page. This advantage depends on the state of the web, however, as P3 was ahead on the mayor in rounds~2 and~3.

\textbf{Sufficiency as a signal.} Attributes that met \eqref{eq:sufficiency} were correct in 96\% of the cases, against 43\% for attributes that used up their queries without becoming sufficient. All null cells are among the latter, so P3 searched for a value that does not exist until its queries ran out and then left the cell empty. The tag could thus flag cells that need checking, although it separates filled from empty cells far better than right from wrong values. Of the 68 cells that were sufficient but wrong, 56 never received a free-form query, and most concern changing figures such as populations.

\textbf{Entity coverage.} All pipelines lose less accuracy from head to tail entities than from easy to hard attributes (Table~\ref{tab:strat}), and P3's lead over P1 shrinks from 7.4 to 1.4 points. The tiers are defined by page views on one site, while retrieval searches the whole web, where a tail athlete may still have a federation profile and a tail phone a specification page in several shops. Matching removed about as many sources for tail entities (3.0\%) as for head entities (2.6\%). What does change with coverage is the agreement of the evidence. The candidates of tail entities differ more often (25.6\% of the cells with at least two candidates, against 19.4\% for head entities), so a single weak page carries more weight. Within W2T-Bench, retrieval-augmented table completion thus appears less sensitive to popularity than parametric knowledge was reported to be \cite{mallen2023not}. The special entities caused almost no wrong-entity values. For the small namesakes of large cities, no pipeline returned a value of the larger city, and for the regional variants of phones, no pipeline filled a single wrong value.

\textbf{Input type.} On the 590 cells per pipeline that were to be filled under both inputs, known values helped P2 most (+2.0 points), P3 slightly (+1.0) and left P1 unchanged ($-$0.2). For P3, the gain was concentrated on tail entities (+5.9 points). Known values make broad entity queries more specific and leave more of P3's budget per remaining cell, but add little to cell queries that already target one attribute. They can also mislead. For Mika\"el Kingsbury, the suffix \emph{represented country CAN, sport Freestyle Skiing, medals won 2} steered P1's search towards all-time medal tables of freestyle skiing instead of the 2026 medal table.

\subsection{Error Analysis}
\label{sec:res-errors}

\begin{table}[!t]
\centering
\caption{Failing cells, pooled over datasets and input types, round~1, by the last checkpoint their evidence passed (share of the pipeline's failures in \%). No cell was a retrieval failure.}
\label{tab:stage}
\footnotesize
\setlength{\tabcolsep}{3.5pt}
\begin{tabular}{@{}lrrrrr@{}}
\toprule
 & & & \multicolumn{2}{c}{\textbf{Extraction}} & \\
\cmidrule(lr){4-5}
 & \textbf{Failures} & \textbf{Matching} & \textbf{empty} & \textbf{value} & \textbf{Fusion} \\
\midrule
P1 & 262 & 0.4 & 71.4 & 15.6 & 12.6 \\
P2 & 516 & 0.0 & 90.5 & 5.4 & 4.1 \\
P3 & 171 & 0.0 & 56.1 & 24.6 & 19.3 \\
\bottomrule
\end{tabular}
\end{table}

This subsection examines why cells fail, first by locating the stage at which the evidence of a failing cell was lost, then by identifying the causes behind these losses. Each failing cell is attributed automatically to the last checkpoint its evidence passed, namely retrieval, entity matching, extraction or fusion. A cell with candidates shows that retrieval and matching succeeded, and a fusion failure requires a correct candidate that fusion did not choose, which separates values that were never extracted from values that were extracted but not chosen. To identify the causes, failing cells were sampled from every checkpoint for diversity across dataset, difficulty and coverage, and read against their sources until no new cause appeared. This review shows which causes occur, not how often.

\textbf{Stages.} Little evidence is lost before extraction (Table~\ref{tab:stage}). Every search returned five sources, matching labelled 3.2\% of 16{,}325 sources as another entity, and it removed all retrieved passages for a single cell in round~1: the mayor of Manchester, whose five pages all concerned the elected Mayor of Greater Manchester, while the city itself is led by its council leader. Most failing cells reached extraction, which found no statement of the attribute in the sources. These cells thus seem to be failures of \emph{retrieval relevance}, where the search returned pages about the right entity but not the page that answers the attribute. P3 leaves 96 answerable cells empty, against 188 for P1 and 467 for P2, while its number of wrong values (75) is about the same as P1's (74). Adaptive allocation of searches thus seems to turn empty cells into filled ones without making the values more reliable, and P3's higher share of value and fusion failures mainly reflects that it has fewer empty cells. The failure rate grows with difficulty for every pipeline, from 2.8\%, 12.3\% and 1.5\% of the easy cells to 36.9\%, 68.9\% and 23.3\% of all hard cells including those with null reference for P1, P2 and P3, and 87--99\% of the hard failures are empty extractions. Failures on medium attributes are rarer but mostly wrong values, concentrated on the time-sensitive city attributes, where evidence exists but disagrees.

\textbf{Matching and extraction.} Matching removed most sources in the product dataset (6.5\%), whose regional variants and sibling models share most of their name with the entity, and the manual review found no usable page among the rejected ones. Of the 15{,}070 extracted candidates, about half were stated by a source, a quarter derived and a fifth normalised to the schema. Derivation is thus a regular part of extraction rather than an exception, which the cross-source license of the cell template makes possible for multi-hop attributes.

\textbf{Fusion.} Fusion was the last checkpoint for 87 cells, 9.2\% of all failures. By definition, each of them had a correct candidate that fusion did not choose. In 24 cells, the correct value had fewer supporting candidates than a wrong one, and in 41 the two were tied, 21 of these ties being decided by the reputation tiebreak. Only in 22 cells did the correct value have a majority, all of them under the \emph{most recent} resolver, which by design prefers the newest dated claim. In nearly all fusion failures, the resolver thus seems to have applied its rule correctly to evidence in which the wrong value was at least as well represented. Judged alone, fusion would appear responsible for a tenth of the failures, which illustrates why integration steps are best evaluated together \cite{steiner2026madi}.

\begin{table}[!t]
\centering
\caption{Representative cases (Unfilled-table setting): expected value, observed outputs and the cause of the failure.}
\label{tab:cases}
\scriptsize
\setlength{\tabcolsep}{2.5pt}
\renewcommand{\arraystretch}{1.08}
\begin{tabular}{@{}p{1.75cm}p{1.45cm}p{5.2cm}@{}}
\toprule
\textbf{Cell (expected)} & \textbf{Output} & \textbf{Cause} \\
\midrule
Sidney Crosby, ranked above host (false) & P1, P3: false\newline P2: empty & Query--need mismatch (P2). The entity query returns athlete profiles without a medal table. The cell queries of P1 and P3 find it and derive the value across two sources. \\
\addlinespace
Benjamin Lynch, ranked above host (false) & P1: false\newline P2, P3: empty & Evidence split across turns (P3). One cell turn finds the delegation and the host, the next the final medal table, but extraction reads each turn on its own. \\
\addlinespace
Shanghai, mayor (Zhu Zhongming) & P1: correct\newline P2, P3: Gong Zheng & Temporal lag (P2, P3). The mayor changed in September~2026. P2's page predates the change, and P3 accepts the same candidate as sufficient, while P1's five sources include the change. \\
\addlinespace
iPhone~11~Pro, battery difference (388) & P1: 532\newline P2, P3: 388 & Erroneous source (P1). Some pages carry a rumoured pre-launch capacity, and the reputation tiebreak chooses the best-linked of three values. \\
\bottomrule
\end{tabular}
\end{table}

\begin{table}[!t]
\centering
\caption{Failure causes found in the manual review of 200 failing cells, grouped by where the cause lies. The review shows which causes occur, not how often.}
\label{tab:causes}
\scriptsize
\setlength{\tabcolsep}{2.5pt}
\renewcommand{\arraystretch}{1.08}
\begin{tabular}{@{}p{1.3cm}p{2.05cm}p{5.05cm}@{}}
\toprule
\textbf{Group} & \textbf{Cause} & \textbf{Example} \\
\midrule
Retrieval & query--need mismatch & entity query returns profiles without the medal table \\
 & scarce evidence & predecessor screen areas, GPU named without its designer \\
 & truncated passage & flattened comparison table cut before the model name \\
\addlinespace[1pt]
Source & temporal lag & a former mayor or delegation, earlier census \\
content & scope mismatch & metropolitan instead of city-proper population, state instead of national GDP \\
 & erroneous source & rumoured pre-launch battery capacity, copied by later pages \\
\addlinespace[1pt]
Extraction & derivation or normalisation error & long-term GDP trend applied to one year, ``in excess of 3 million'' written as $>$3 \\
\addlinespace[1pt]
Matching & wrong-entity evidence & all pages concern the Mayor of Greater Manchester (correctly rejected) \\
\addlinespace[1pt]
Object & reference definition & several founding years, three capitals of South Africa \\
\addlinespace[1pt]
Design & budget constraint & sub-facts retrieved in separate P3 turns \\
\bottomrule
\end{tabular}
\end{table}

\textbf{Causes.} The manual review suggests that empty cells trace back mostly to retrieval and wrong values mostly to the content of the pages (Table~\ref{tab:causes}). A query--need mismatch was the most common cause of empty cells, above all for P2, whose single query cannot express eight needs at once. Under the evidence-only rule, such related but irrelevant context leads to an empty cell rather than a contaminated answer. Wrong values arose mostly from temporal lag, scope mismatches and erroneous sources, which resemble the outdated values and values at another level of detail that \cite{ritze2016profiling} found in fused web data. They also interact with the resolvers, since the newest page about a population is often an estimate for another scope. Errors of the model were rare, and the review found no value that contradicted the passages it cites and no case in which the model's own belief overrode correct evidence. Table~\ref{tab:cases} follows four such cells through the pipelines.

\textbf{Synthesis.} Read together, the error analysis may explain the comparison. Since almost no evidence is lost before extraction and the manual review found few extraction errors, a pipeline's accuracy seems to be set mainly by how often its searches reach a page that states the value or the facts it is derived from. This would explain why the pipelines differ in output density but hardly in precision, why P3's gains concentrate on hard attributes, whose evidence a template query rarely reaches, and why tail entities differ mainly in the agreement of their sources. It may also explain the limits of agency. More searches can repair a query that misses the need, but they cannot make outdated, differently scoped or erroneous pages agree, so P1 and P3 commit about the same number of wrong values. Retrieval quality and precise definitions of each attribute's scope and time thus seem to be the most direct levers, before more autonomy.

\section{Related Work}
\label{sec:related}

Systems that fill table cells differ mainly in two respects, namely where their values come from and how they control retrieval. Values may come from structured stores such as web tables and knowledge bases, from data lakes built to contain the answer, from the model's parametric knowledge, or from the live web. Retrieval may be a static process or an agentic loop that decides when and what to search next \cite{singh2025agentic, li2025towards}. Our pipelines retrieve from the live web excluding the reference sources, cover both static and adaptive control, and resolve conflicting values by explicit fusion rather than inside the generator, where LLMs tend to over-trust less credible sources \cite{ge2025resolving}. Table~\ref{tab:related} places the reported results of related systems next to ours. Since their tasks and data differ, these results are not directly comparable, and the comparison aims to place our results in context rather than to rank them.

\textbf{Table augmentation from structured sources.} Before LLMs, table completion methods searched corpora of structured data. InfoGather matches an incomplete table against a web table corpus and takes the missing values from the matching tables, targeting values that are themselves entities \cite{yakout2012infogather}. InfoGather+ extends this to numerical and time-varying attributes by annotating columns with their unit, scale and year \cite{zhang2013infogather+}. CellAutoComplete suggests values for an empty cell from Wikipedia tables and a knowledge base, keeps the evidence behind each value and may leave a cell empty \cite{zhang2019auto}. These systems established what reconciling values requires, but they can fill a cell only if a matching table or record exists. Unstructured web pages and conflicting sources were accordingly named as open challenges at the time \cite{zhang2020web}, which LLMs have since made practical to address.

\begin{table}[!t]
\centering
\caption{Reported results of related systems and of this paper (Unfilled-table setting unless stated). The tasks and data differ, so the results are not directly comparable. CA: cell accuracy, Prec.: precision of filled cells, OD: output density, FCR: fully-correct rate.}
\label{tab:related}
\scriptsize
\setlength{\tabcolsep}{2.5pt}
\renewcommand{\arraystretch}{1.05}
\begin{tabular}{@{}p{1.8cm}p{1.75cm}p{2.4cm}p{1.75cm}@{}}
\toprule
\textbf{System} & \textbf{Source} & \textbf{Reported result} & \textbf{Closest here} \\
\midrule
\multicolumn{4}{@{}l}{\textit{Without retrieval}} \\
WikiTabGen \cite{berkovitch2025generating} & parametric knowledge & best F1 30.9\% with oracle keys & -- \\
\addlinespace
\multicolumn{4}{@{}l}{\textit{Static workflows}} \\
RATA \cite{glass2023retrieval} & data-lake tables, trained reader & cell filling as ranking: MRR 33.6--34.3 & -- \\
Shi et al.\ \cite{shi2025data} & data lake, top-5 snippets & acc.\ 0.902--0.979 & Partially filled-table CA: P3 91.0\%, P1 84.6\% \\
LakeFill \cite{yang2025data} & data lake, reranked tuples & exact match 0.907--0.978 & as above \\
PRPMI \cite{huang2024missing} & data lake or web, top document & one categorical value: acc.\ 86.9--100\% & easy attributes: P3 98.4\%, P1 96.9\% \\
Lyu et al.\ \cite{lyu2023improving} & web search, majority vote & one categorical column: acc.\ 0.746--0.815 & as above \\
\addlinespace
\multicolumn{4}{@{}l}{\textit{Agentic workflows}} \\
WideSearch \cite{wong2026widesearch} & live web, agents & table success $\le$5.1\% & FCR: P3 56.0\% \\
DeepWideSearch \cite{lan2025deepwidesearch} & live web, agents & success 2.39\% & hard attributes: P3 73.6\% \\
Table-as-Search \cite{lan2026table} & live web, planner and sub-agents & success 3.5\%, item F1 60.5\% & FCR and CA as here \\
WebSwarm \cite{song2026webswarm} & live web, sub-agents & success 7.0\%, item F1 74.4\% & CA: P3 89.9\% \\
TRACE \cite{kumar2026trace} & catalogue, then web & acc.\ 98.2\% at 74.7\% coverage & P3: Prec.\ 95.7\% at OD 92.1\% \\
\addlinespace
This paper & live web, reference excluded & CA 85.1 / 70.4 / 89.9\% (P1 / P2 / P3) & \\
\bottomrule
\end{tabular}
\end{table}

\textbf{Retrieval-augmented imputation.} RATA retrieves related tables from a corpus and reads them with a trained transformer, treating cell filling as ranking \cite{glass2023retrieval}. The framework of Shi et al.\ \cite{shi2025data} and LakeFill \cite{yang2025data} retrieve tuples or snippets from data lakes and let an LLM fill the missing value, with reranking in LakeFill. All three retrieve in a single, static pass from a corpus that is built to contain the answer, and the data-lake systems report high accuracies. Since imputation fills a partial table, our partially filled-table setting is the closest counterpart. P3 reaches 91.0\% there, at the lower end of their range, and 98.9\% on the athlete dataset, at its upper end. Our task seems harder in three respects. The pipelines search the web without the reference sources, a quarter of the cells belong to hard, mostly multi-hop attributes, and identifiers and static numbers are compared exactly. The two static systems we identified that query a web search engine fill one categorical attribute per tuple. PRPMI chooses among values seen in training, using the top web document \cite{huang2024missing}, and Lyu et al.\ let an LLM answer from each top search result and take a majority vote, without entity matching or normalisation \cite{lyu2023improving}. P1 resembles the latter but adds entity matching and typed fusion. On our easy attributes, likewise single facts, P1 and P3 reach 96.9\% and 98.4\%, which suggests that per-cell search with entity matching and rule-based fusion carries over well to single-fact attributes.

\textbf{Agentic table filling.} Deep research agents browse the live web over long trajectories \cite{huang2025deep}. WideSearch asks agents to find the entities that satisfy a query and to fill their attributes from the web, with ground truth restricted to facts that are stable over time \cite{wong2026widesearch}, and DeepWideSearch adds multi-hop reasoning per entity \cite{lan2025deepwidesearch}. Table-as-Search keeps the table in an external database, where empty cells serve as a search plan for sub-agents \cite{lan2026table}, and WebSwarm lets a root agent recursively delegate sub-tasks to search agents \cite{song2026webswarm}. Commercial services that fill user-defined columns from the web, such as those of Exa, neither disclose which methods they use nor publish comparable evaluation results. In contrast to these systems, P3 uses a deterministic controller with a fixed budget, and the model only writes targeted queries. The agentic systems report low table-level success rates (2.39--7.0\%) but considerably higher item-level scores. Our task differs in that the entity list is given, so the fully-correct rate is a row-level rather than a table-level measure, cells are scored by rules rather than by an LLM judge, and the ground truth includes time-sensitive facts. P3's fully-correct rate of 56.0\% and cell accuracy of 89.9\% therefore suggest only that a bounded workflow reaches a reliability on our task that open-ended agents do not yet reach on the harder wide-search task. The structure of the failures carries over more directly. WideSearch and DeepWideSearch trace theirs to planning, such as incomplete query decomposition, to evidence, such as wrong-target evidence and fallback on parametric knowledge, and to execution, such as failed tool calls and context overflow. P3 was designed against these modes, and the results are consistent with the design. Its queries decompose hard attributes, namesakes produced almost no wrong-entity values, no reviewed value overrode its evidence, and the context of every call stayed bounded. The remaining failures are evidence failures of another kind, such as pages that do not state the fact, truncated passages and sub-facts spread over separate turns.

\textbf{Catalogue enrichment.} TRACE seems closest to our work. Its agents fill missing attributes of known products, use a page only after checking that it describes the target product, annotate values with their provenance, abstain when evidence conflicts, and let a judge agent check each value \cite{kumar2026trace}. Unlike TRACE, our pipelines resolve conflicting candidates by fusion instead of abstaining, and they draw only on the web rather than on catalogue data first. Compared with TRACE, P3's values are slightly less precise (95.7\% against 98.2\%) at a higher output density (92.1\% against 74.7\% coverage). Restricting P3 to the cells that met its sufficiency criterion changes this only slightly, to 96.0\% precision at 87.3\% coverage, since the criterion decides when to stop searching rather than verifying values.

\textbf{Discussion.} Overall, the comparison seems to support the premise that the live web can serve as an alternative to a structured store as the source of table values in the studied domains, at costs of under two US cents per filled cell for the best pipeline, provided that values are extracted from evidence and reconciled by fusion. The best pipeline's accuracy lies within the range reported for data-lake imputation, although its evidence has to be found on the open web. Compared with autonomous agents, the bounded design seems to avoid most of the planning and execution failures they report, while evidence failures remain. This places the bottleneck where the agentic RAG literature expects it, since retrieval quality limits all systems and agentic reasoning helps by improving retrieval rather than by compensating for it \cite{singh2025agentic}.

\section{Conclusion}
\label{sec:conclusion}

This paper investigated how the organisation of retrieval affects the accuracy, coverage and cost of table completion using data from the live web. Within \fw{}, an evaluation framework in which pipelines share entity matching, evidence-only extraction and deterministic fusion, every filled value stays connected to its evidence. On \bench{}, a benchmark of 1{,}200 cells with graded difficulty and entity coverage, all three pipelines generated correct values for 95--96\% of the cells they filled, and almost all cells without a true value stayed empty. The pipelines thus differed mainly in how many cells they filled.

\textbf{RQ1: Pipeline comparison.} Among the static workflows, the unit of retrieval mainly decides coverage. The value-wise pipeline outperformed the record-wise pipeline in every dataset and round (85.1\% against 70.4\% cell accuracy), almost entirely through empty cells: the record-wise pipeline left 26.8\% of the answerable cells empty against 10.3\%. Per-cell retrieval, however, cost about five times as much. The adaptive RAG pipeline was the most accurate in every dataset, input type and round, with 89.9\% cell accuracy and 56\% of the rows complete without an error, against 36\% for the value-wise pipeline. It turned 66 of the 121 cells that the value-wise pipeline left empty into correct values without filling any of them wrongly, with 41\% fewer searches and approximately 26\% lower cost, at about 1.6 US cents per filled cell. Additional searches did not, however, make filled values more reliable, and the sufficiency rule could accept an outdated consensus on changing facts.

\textbf{RQ2: Attribute difficulty and web coverage.} The differences between the pipelines grew with attribute difficulty. On easy attributes, the value-wise and adaptive RAG pipelines were almost equally accurate (97.2\% and 98.5\%), whereas on hard attributes the record-wise pipeline reached 25.5\%, the value-wise pipeline 60.1\% and the adaptive RAG pipeline 75.0\%. The adaptive RAG pipeline's advantage lay above all on bridge comparisons, where its generated queries name each sub-fact. Entity web coverage mattered less. From head to tail entities, accuracy fell by 2--3 points for the static pipelines and by 9.0 points for the adaptive RAG pipeline (93.1\% to 84.1\%), whose lead over the value-wise pipeline shrank from 7.4 to 1.4 points. Tail entities were still found, but their candidate values differed more often (25.6\% against 19.4\% of the cells with at least two candidates), so a single weak page carried more weight in fusion. In our experiments, additional targeted searches helped most for attributes that combine facts about two entities, and less where the evidence about an entity was scarce or conflicting.

\textbf{Partially filled tables.} On the same cells in both settings, known values of a partially filled table helped modestly, by 2.0 points for the record-wise and 1.0 point for the adaptive RAG pipeline, and mainly for rare entities, where the adaptive RAG pipeline gained 5.9 points. Disambiguation was rarely the problem, as namesakes and regional variants produced almost no wrong-entity values even from entity names alone, and a known value could also narrow a query beyond what an attribute needs.

Overall, how retrieval is organised seems to decide how much of a table can be filled, whereas many of the remaining wrong values seem to stem from the evidence, in outdated, differently scoped or erroneous pages. This suggests investing in retrieval quality and in precise definitions of each attribute's scope and time before granting more autonomy. The study is limited to three well-documented domains, one search API and one LLM, and the influence of the model's parametric knowledge was not studied systematically. Future work could generate queries for all cells, extract across agentic turns, learn source reliability across tables and extend the bounded adaptation design one decision at a time towards full autonomy. Since values come from retrieved evidence only, the approach may also carry over to internal document collections that no LLM has seen.

\end{document}